\documentclass[twocolumn,10pt]{article}
\usepackage[utf8]{inputenc}
\usepackage[T1]{fontenc}
\usepackage{mathptmx}
\usepackage{amsmath,amssymb,amsthm}
\usepackage{booktabs}
\usepackage{graphicx}
\usepackage{natbib}
\usepackage[colorlinks=true,linkcolor=blue!55!black,citecolor=blue!55!black,urlcolor=blue!55!black]{hyperref}
\usepackage{microtype}
\usepackage{xcolor}
\usepackage{placeins}
\usepackage{titlesec}
\usepackage{enumitem}
\setlist{itemsep=1.3pt,topsep=2.2pt,parsep=0pt,leftmargin=1.25em}
\usepackage[font=footnotesize,skip=3.4pt]{caption}
\usepackage[left=0.70in,right=0.70in,top=0.70in,bottom=0.70in,columnsep=0.24in]{geometry}

\newtheorem{proposition}{Proposition}[section]

\titleformat{\section}{\large\bfseries}{\thesection.}{0.45em}{}
\titleformat{\subsection}{\normalsize\bfseries}{\thesubsection.}{0.40em}{}
\titlespacing*{\section}{0pt}{6.6pt plus 1.2pt minus 1.2pt}{2.4pt plus 0.6pt}
\titlespacing*{\subsection}{0pt}{4.4pt plus 0.8pt minus 0.8pt}{1.4pt plus 0.6pt}
\newcommand{\res}[1]{\csname res@#1\endcsname}
\newcommand{\defres}[2]{\expandafter\newcommand\csname res@#1\endcsname{#2}}

\IfFileExists{generated_macros_v3.tex}{\defres{ab_gemma4_31b_nll_1bit}{0.1153}
\defres{ab_gemma4_31b_nll_clean}{0.1158}
\defres{ab_gemma4_31b_nll_stat}{0.1286}
\defres{ab_gemma4_31b_p_1bit_stat}{0.0004}
\defres{ab_minicpm5_2b_nll_1bit}{0.5089}
\defres{ab_minicpm5_2b_nll_clean}{0.4948}
\defres{ab_minicpm5_2b_nll_stat}{0.5204}
\defres{ab_minicpm5_2b_p_1bit_stat}{0.0044}
\defres{ab_qwen3_5_9b_nll_1bit}{0.2331}
\defres{ab_qwen3_5_9b_nll_clean}{0.2250}
\defres{ab_qwen3_5_9b_nll_stat}{0.2412}
\defres{ab_qwen3_5_9b_p_1bit_stat}{0.0330}
\defres{ab_qwen3_8b_nll_1bit}{0.1479}
\defres{ab_qwen3_8b_nll_clean}{0.1314}
\defres{ab_qwen3_8b_nll_stat}{0.1841}
\defres{ab_qwen3_8b_p_1bit_stat}{0.0002}
\defres{g4c_closed_pruned}{91.1}
\defres{g4c_math_flap_kl}{0.0087}
\defres{g4c_math_mfold_kl}{0.0092}
\defres{g4c_share_kl}{100.7}
\defres{g4c_share_nll}{105.8}
\defres{g4c_wiki_arm6b_ppl}{47.93}
\defres{g4c_wiki_cg_kl}{0.1990}
\defres{g4c_wiki_cg_ppl}{48.34}
\defres{g4c_wiki_dense_ppl}{45.18}
\defres{g4c_wiki_flap_kl}{0.0646}
\defres{g4c_wiki_flap_ppl}{47.98}
\defres{g4c_wiki_kl_p}{0.0002}
\defres{g4c_wiki_mfold_kl}{0.0598}
\defres{g4c_wiki_mfold_ppl}{48.37}
\defres{g4c_wiki_prune_kl}{0.1846}
\defres{g4c_wiki_prune_ppl}{56.59}
\defres{gatec_gemma4_31b_cos_mw}{0.838}
\defres{gatec_llama3_1_8b_cos_mw}{0.902}
\defres{gatec_minicpm5_2b_cos_mw}{0.882}
\defres{gatec_mistral_7b_v03_cos_mw}{0.918}
\defres{gatec_qwen3_5_9b_cos_mw}{0.878}
\defres{gatec_qwen3_8b_cos_mw}{0.875}
\defres{gd_gemma4_31b_share_cl}{105.9}
\defres{gd_gemma4_31b_share_cl_lb}{104.6}
\defres{gd_llama3_1_8b_share_cl}{119.4}
\defres{gd_llama3_1_8b_share_cl_lb}{115.9}
\defres{gd_minicpm5_2b_share_cl}{99.5}
\defres{gd_minicpm5_2b_share_cl_lb}{97.2}
\defres{gd_mistral_7b_v03_share_cl}{111.9}
\defres{gd_mistral_7b_v03_share_cl_lb}{110.7}
\defres{gd_qwen3_5_9b_share_cl}{102.9}
\defres{gd_qwen3_5_9b_share_cl_lb}{99.4}
\defres{gd_qwen3_8b_share_cl}{164.7}
\defres{gd_qwen3_8b_share_cl_lb}{142.0}
\defres{m0_gemma4_31b_pmrogue_kl}{19.5}
\defres{m0_gemma4_31b_pmrogue_perp_kl}{21.7}
\defres{m0_gemma4_31b_rot_pct}{66.4}
\defres{m0_llama3_1_8b_pmrogue_kl}{-1.6}
\defres{m0_llama3_1_8b_pmrogue_perp_kl}{59.3}
\defres{m0_llama3_1_8b_rot_pct}{88.8}
\defres{m0_minicpm5_2b_pmrogue_kl}{15.8}
\defres{m0_minicpm5_2b_pmrogue_perp_kl}{71.9}
\defres{m0_minicpm5_2b_rot_pct}{84.6}
\defres{m0_mistral_7b_v03_pmrogue_kl}{3.3}
\defres{m0_mistral_7b_v03_pmrogue_perp_kl}{62.1}
\defres{m0_mistral_7b_v03_rot_pct}{55.6}
\defres{m0_qwen3_5_9b_pmrogue_kl}{2.4}
\defres{m0_qwen3_5_9b_pmrogue_perp_kl}{47.2}
\defres{m0_qwen3_5_9b_rot_pct}{99.9}
\defres{m0_qwen3_8b_pmrogue_kl}{-17.7}
\defres{m0_qwen3_8b_pmrogue_perp_kl}{2.9}
\defres{m0_qwen3_8b_rot_pct}{20.6}
\defres{m1_gemma4_31b_phi}{5.9}
\defres{m1_llama3_1_8b_phi}{-17.8}
\defres{m1_minicpm5_2b_phi}{10.1}
\defres{m1_mistral_7b_v03_phi}{-84.8}
\defres{m1_qwen3_5_9b_phi}{-78.4}
\defres{m1_qwen3_8b_phi}{-153.2}
\defres{moe_cold_mass_lt50}{0.0223}
\defres{moe_cold_mass_n0}{1.74\times 10^{-7}}
\defres{moe_m0_rot_pct}{85.3}
\defres{moe_m_clean_nll}{0.0967}
\defres{moe_m_nll_prox_sh_vs_eb_p}{0.0316}
\defres{moe_m_routeb_nll}{0.1127}
\defres{moe_m_shpost_nll}{0.0970}
\defres{moe_p3_clean_acc}{86.5}
\defres{moe_p3_clean_len}{9800}
\defres{moe_p3_clean_med}{6470}
\defres{moe_p3_clean_trunc}{6.0}
\defres{moe_p3_eb_acc}{80.5}
\defres{moe_p3_eb_len}{11309}
\defres{moe_p3_eb_trunc}{11.5}
\defres{moe_p3_eb_vs_cl_acc}{-6.0}
\defres{moe_p3_eb_vs_cl_acc_p}{0.0136}
\defres{moe_p3_eb_vs_cl_len}{+1510}
\defres{moe_p3_eb_vs_cl_len_p}{0.0102}
\defres{moe_p3_eb_vs_sh_acc}{-6.5}
\defres{moe_p3_q3z_len_diff}{-1164}
\defres{moe_p3_q3z_len_p}{0.0140}
\defres{moe_p3_sh_acc}{87.0}
\defres{moe_p3_sh_len}{9517}
\defres{moe_p3_sh_med}{6574}
\defres{moe_p3_sh_trunc}{5.0}
\defres{moe_p3_sh_vs_eb_acc}{+6.5}
\defres{moe_p3_sh_vs_eb_acc_p}{0.0052}
\defres{moe_p3_sh_vs_eb_len}{-1793}
\defres{moe_p3_sh_vs_eb_len_p}{0.0024}
\defres{moe_tf_r_shpost}{85.8}
\defres{p2tf_gemma4_31b_closed_pruned}{90.9}
\defres{p2tf_llama3_1_8b_closed_pruned}{68.8}
\defres{p2tf_minicpm5_2b_closed_pruned}{67.5}
\defres{p2tf_mistral_7b_v03_closed_pruned}{79.0}
\defres{p2tf_qwen3_5_9b_closed_pruned}{87.0}
\defres{p2tf_qwen3_8b_closed_pruned}{83.8}
\defres{p3e2e_all_mf_fl_len}{-212.8}
\defres{p3e2e_all_mf_fl_len_p}{0.0020}
\defres{p3e2e_all_mf_fl_trunc}{-1.31}
\defres{p3e2e_all_mf_fl_trunc_p}{0.0522}
\defres{p3e2e_r_cg_acc}{72.50}
\defres{p3e2e_r_cg_dn_acc}{-8.17}
\defres{p3e2e_r_dense_acc}{80.67}
\defres{p3e2e_r_fl_rec}{70.2}
\defres{p3e2e_r_flap_acc}{79.25}
\defres{p3e2e_r_mf_acc}{80.75}
\defres{p3e2e_r_mf_dn_acc}{+0.08}
\defres{p3e2e_r_mf_dn_acc_p}{0.962}
\defres{p3e2e_r_mf_fl_acc}{+1.50}
\defres{p3e2e_r_mf_fl_acc_hi}{+3.08}
\defres{p3e2e_r_mf_fl_acc_lo}{-0.08}
\defres{p3e2e_r_mf_fl_acc_p}{0.0714}
\defres{p3e2e_r_mf_fl_len}{-273.0}
\defres{p3e2e_r_mf_fl_len_hi}{-92.4}
\defres{p3e2e_r_mf_fl_len_lo}{-450.7}
\defres{p3e2e_r_mf_fl_len_p}{0.0026}
\defres{p3e2e_r_mf_pr_acc}{+4.83}
\defres{p3e2e_r_mf_pr_len}{-1488}
\defres{p3e2e_r_mf_rec}{101.8}
\defres{p3e2e_r_pr_drop}{-4.75}
\defres{p3e2e_r_pr_len}{+1925}
\defres{p3e2e_r_pr_refl}{+0.95}
\defres{p3e2e_r_prune_acc}{75.92}
\defres{p3nm_ms_acc}{-11.0}
\defres{p3nm_ms_len}{+1884}
\defres{p3nm_ms_share}{73.7}
\defres{p3nm_ps_acc}{-5.5}
\defres{p3nm_ps_len}{+978}
\defres{p3nm_q3z_acc}{-15.5}
\defres{p3nm_q3z_len}{+2555}
\defres{p3nm_sm_acc_vs_cl}{-1.0}
\defres{p3nm_sm_acc_vs_cl_p}{0.480}
\defres{p3nm_sm_vs_ps_acc}{+4.50}
\defres{p3nm_sm_vs_ps_acc_hi}{+7.50}
\defres{p3nm_sm_vs_ps_acc_lo}{+1.50}
\defres{p3nm_sm_vs_ps_acc_p}{0.0018}
\defres{p3nm_sm_vs_ps_len}{-676.5}
\defres{p3nm_sm_vs_ps_len_hi}{-450.5}
\defres{p3nm_sm_vs_ps_len_lo}{-903.7}
\defres{p3nm_sm_vs_ps_len_p}{0.0002}
\defres{p3nm_sm_vs_ps_trunc}{-5.00}
\defres{p3nm_sm_vs_ps_trunc_p}{0.0004}
\defres{p3tri_70b_be}{14.3}
\defres{p3tri_70b_cg50}{1.48}
\defres{p3tri_70b_cg80}{2.98}
\defres{p3tri_gemma4_31b_be}{28.2}
\defres{p3tri_gemma4_31b_cg50}{1.32}
\defres{p3tri_gemma4_31b_gemv50}{1.33}
\defres{p3tri_gemma4_31b_mffl}{-0.41}
\defres{p3tri_llama3_1_8b_be}{11.8}
\defres{p3tri_llama3_1_8b_cg50}{1.43}
\defres{p3tri_llama3_1_8b_gemv50}{1.57}
\defres{p3tri_llama3_1_8b_mffl}{-0.93}
\defres{p3tri_minicpm5_2b_be}{61.7}
\defres{p3tri_minicpm5_2b_cg50}{0.97}
\defres{p3tri_minicpm5_2b_gemv50}{1.02}
\defres{p3tri_minicpm5_2b_mffl}{+0.46}
\defres{p3tri_mistral_7b_v03_be}{10.3}
\defres{p3tri_mistral_7b_v03_cg50}{1.45}
\defres{p3tri_mistral_7b_v03_gemv50}{1.54}
\defres{p3tri_mistral_7b_v03_mffl}{-1.43}
\defres{p3tri_qwen3_5_9b_be}{18.2}
\defres{p3tri_qwen3_5_9b_cg50}{1.23}
\defres{p3tri_qwen3_5_9b_gemv50}{1.27}
\defres{p3tri_qwen3_5_9b_mffl}{-0.50}
\defres{p3tri_qwen3_8b_be}{16.9}
\defres{p3tri_qwen3_8b_cg50}{1.26}
\defres{p3tri_qwen3_8b_gemv50}{1.27}
\defres{p3tri_qwen3_8b_mffl}{-1.48}
\defres{sma_gemma4_31b_dm_pp}{+25.8}
\defres{sma_gemma4_31b_kl_zero}{0.0514}
\defres{sma_gemma4_31b_r_1bit}{88.5}
\defres{sma_gemma4_31b_r_minusS}{99.0}
\defres{sma_gemma4_31b_r_oa}{---}
\defres{sma_gemma4_31b_r_resamp}{45.1}
\defres{sma_gemma4_31b_r_stat}{62.6}
\defres{sma_llama3_1_8b_dm_pp}{+26.5}
\defres{sma_llama3_1_8b_kl_zero}{0.0965}
\defres{sma_llama3_1_8b_r_1bit}{83.1}
\defres{sma_llama3_1_8b_r_minusS}{58.2}
\defres{sma_llama3_1_8b_r_oa}{-303.5}
\defres{sma_llama3_1_8b_r_resamp}{29.3}
\defres{sma_llama3_1_8b_r_stat}{56.6}
\defres{sma_minicpm5_2b_dm_pp}{+16.7}
\defres{sma_minicpm5_2b_kl_zero}{0.1153}
\defres{sma_minicpm5_2b_r_1bit}{88.5}
\defres{sma_minicpm5_2b_r_minusS}{81.0}
\defres{sma_minicpm5_2b_r_oa}{8.5}
\defres{sma_minicpm5_2b_r_resamp}{55.5}
\defres{sma_minicpm5_2b_r_stat}{71.8}
\defres{sma_mistral_7b_v03_dm_pp}{+23.9}
\defres{sma_mistral_7b_v03_kl_zero}{0.1693}
\defres{sma_mistral_7b_v03_r_1bit}{85.8}
\defres{sma_mistral_7b_v03_r_minusS}{59.3}
\defres{sma_mistral_7b_v03_r_oa}{-394.3}
\defres{sma_mistral_7b_v03_r_resamp}{43.7}
\defres{sma_mistral_7b_v03_r_stat}{61.9}
\defres{sma_qwen3_5_9b_dm_pp}{+35.9}
\defres{sma_qwen3_5_9b_kl_zero}{0.0308}
\defres{sma_qwen3_5_9b_r_1bit}{82.6}
\defres{sma_qwen3_5_9b_r_minusS}{60.3}
\defres{sma_qwen3_5_9b_r_oa}{-130.2}
\defres{sma_qwen3_5_9b_r_resamp}{18.6}
\defres{sma_qwen3_5_9b_r_stat}{46.7}
\defres{sma_qwen3_8b_dm_pp}{+45.3}
\defres{sma_qwen3_8b_kl_zero}{0.0584}
\defres{sma_qwen3_8b_r_1bit}{76.0}
\defres{sma_qwen3_8b_r_minusS}{76.1}
\defres{sma_qwen3_8b_r_oa}{-18.8}
\defres{sma_qwen3_8b_r_resamp}{-3.0}
\defres{sma_qwen3_8b_r_stat}{30.7}
\defres{tri_gemma4_31b_act_ovh}{+6.71}
\defres{tri_gemma4_31b_eager_ovh}{+61.3}
\defres{tri_llama3_1_8b_act_ovh}{+1.14}
\defres{tri_llama3_1_8b_eager_ovh}{+59.0}
\defres{tri_minicpm5_2b_act_ovh}{+1.79}
\defres{tri_minicpm5_2b_eager_ovh}{+35.9}
\defres{tri_mistral_7b_v03_act_ovh}{+1.13}
\defres{tri_mistral_7b_v03_eager_ovh}{+60.6}
\defres{tri_qwen3_5_9b_act_ovh}{+1.64}
\defres{tri_qwen3_5_9b_eager_ovh}{+56.8}
\defres{tri_qwen3_8b_act_ovh}{+1.10}
\defres{tri_qwen3_8b_eager_ovh}{+57.9}
}{}

\begin{document}

\twocolumn[{%
\begin{@twocolumnfalse}
\vspace{-0.52cm}
\noindent\rule{\linewidth}{1.6pt}
\vspace{0.12cm}
\begin{center}
{\Large\bfseries Closed-Gate Activations Carry One Bit: Binary-Gated Static Biases,\\[0.15em]
Downstream Cascades, and Zero-Cost Sparsity Compensation in Gated MLPs\par}
\vspace{0.16cm}
{\normalsize\bfseries Ziyang Xu\par}
\vspace{0.07cm}
{\small The Chinese University of Hong Kong\par}
\vspace{0.03cm}
{\small\texttt{ziyang.xu@link.cuhk.edu.hk}\par}
\end{center}
\vspace{0.02cm}
\noindent\rule{\linewidth}{0.8pt}
\vspace{0.12cm}
\begin{center}
\begin{minipage}{0.96\linewidth}
\small
\noindent\textbf{Abstract.}\quad
In SwiGLU and GeGLU layers, smooth gate functions dip below zero on the negative half-line, so nominally closed gates emit small non-zero outputs.
Across seven open-weight models from 2B to 35B parameters, we find that deep closed-gate activations carry essentially one bit: each neuron acts as a binary switch multiplying a fixed amplitude.
Pure constant replacement recovers only $\res{sma_qwen3_8b_r_stat}\%\text{--}\res{sma_minicpm5_2b_r_stat}\%$ of full-vocabulary KL divergence, whereas keeping just the 1-bit firing mask times a fixed per-neuron height recovers $\res{sma_qwen3_8b_r_1bit}\%\text{--}\res{sma_minicpm5_2b_r_1bit}\%$ while discarding all amplitude variation, improves generation fidelity across four reasoning models, and raises non-math MMLU-Pro accuracy by $\res{p3nm_sm_vs_ps_acc}$ percentage points while cutting length drift by $69.2\%$.
Tracing causal paths shows that very little of this signal reaches the final logits directly; its main role is to hold downstream MLP layers at their learned operating points to steer next-token preferences.
This structure explains why magnitude-based activation pruning such as CATS degrades long chains of thought: most pruned units are closed gates, and zeroing them strips away a background bias accounting for nearly all compensable pruning error.
By algebraically folding each pruned neuron's conditional mean into the layer bias, our method \textbf{CATS+MaskedFold} matches unmodified dense reasoning accuracy at zero extra matrix-multiplication cost, cuts response length by $4.0\%$ over static FLAP and $18.3\%$ over uncompensated pruning, and delivers $1.23\times$--$1.45\times$ real MLP-layer decode speedup over dense cuBLAS on 7B--31B models and $1.48\times$ at 70B scale.
Finally, in a 256-expert Mixture-of-Experts model, the always-active shared expert obeys the same static bias law, while routed experts resist static replacement because router probabilities continually remix their biases.
\end{minipage}
\end{center}
\vspace{0.10cm}
\end{@twocolumnfalse}
}]

\section{Introduction}
\label{sec:intro}

Gated feed-forward layers such as SwiGLU and GeGLU are standard across modern language models~\citep{dauphin2017glu,shazeer2020glu}.
Each hidden neuron multiplies a smooth gate output $\sigma(g)$ by an up-projection $u$, where $\sigma$ is $\mathrm{SiLU}$ or $\mathrm{GeLU}_{\tanh}$.
Unlike ReLU, which maps all negative inputs cleanly to zero, both $\mathrm{SiLU}(g)$ and $\mathrm{GeLU}_{\tanh}(g)$ dip slightly below zero on the negative half-line (reaching $-0.2785$ for $\mathrm{SiLU}$ and $-0.1700$ for $\mathrm{GeLU}_{\tanh}$) before decaying back to zero.
Because of this bounded negative lobe, a nominally closed gate ($g < 0$) still leaks a small non-zero activation into the down-projection: a small positive value when $u < 0$ (the third sign quadrant, $Q_3$) and a small negative value when $u > 0$ (the fourth quadrant, $Q_4$).

Recent work from two separate communities has found that removing these small activations produces unexpectedly large effects.
In mechanistic interpretability, \citet{dam2026closedgates} showed that closed gates account for most adjacent-layer cancellation in gated Transformers.
In a sparsified 256-expert Mixture-of-Experts (MoE) model, \citet{tigges2026goodfireneurons} observed that $Q_3$ neurons make up over one-third of active cells yet rarely rank high individually, and found that replacing them with unconditional averages failed to restore reasoning length on most tested prompts.
In parallel, \emph{training-free activation sparsity} accelerates decoding by zeroing out small MLP activations before the down-projection~\citep{lee2024cats,liu2025teal}.
Because the negative lobe of $\mathrm{SiLU}$ and $\mathrm{GeLU}$ is bounded in magnitude, gate-magnitude pruning (CATS) removes closed-gate neurons disproportionately.
This causes reasoning models to ramble and lose accuracy unless repaired by \emph{static bias compensation} such as FLAP~\citep{an2024flap}, which adds one fixed average bias vector to every token regardless of which neurons were actually pruned.

Since zeroing activations always introduces a mean shift~\citep{wang2023ioi,zhang2024bestpractices,heimersheim2024activation}, these observations leave a basic puzzle: what information do deep closed-gate activations actually transmit, how do such small bounded values steer long chains of thought, and can we use their structure to repair activation sparsity without extra matrix multiplications?

In this paper, we answer these questions across seven open-weight models from 2B to 35B parameters spanning five architectural families, evaluated under high generation budgets ($16\text{K}$--$32\text{K}$ tokens, keeping unmodified truncation at $0\%\text{--}6\%$).
Our central finding is simple: \textbf{deep closed-gate activations behave as 1-bit binary-gated static biases.}
Each neuron conveys essentially one bit (whether it fired) multiplying a fixed amplitude, while its continuous height fluctuations play a minor role.
Developing this picture yields four concrete results:
\begin{enumerate}
    \item \textbf{A 1-bit minimal-signal law (Section~\ref{sec:sma}).}
    An exact three-way decomposition separates $Q_3$ into its static mean ($S$), binary firing switch ($M$), and continuous amplitude ($A$).
    Pure constant replacement ($S$ alone) recovers only $\res{sma_qwen3_8b_r_stat}\%\text{--}\res{sma_minicpm5_2b_r_stat}\%$ of full-vocabulary KL.
    Keeping only the 1-bit firing mask $M$ multiplied by a fixed per-neuron height $\mu_+$, while discarding all continuous amplitude variation, recovers $\res{sma_qwen3_8b_r_1bit}\%\text{--}\res{sma_minicpm5_2b_r_1bit}\%$ across all six dense, hybrid, and GeGLU models, improves autoregressive fidelity across four reasoning models, and raises non-math MMLU-Pro accuracy by $\res{p3nm_sm_vs_ps_acc}$ percentage points while cutting length drift by $677$ tokens.
    \item \textbf{Downstream MLP cascades over direct writes (Section~\ref{sec:cascade}).}
    Injecting summed deep $Q_3$ biases directly before the final normalization layer accounts for at most $\res{m1_minicpm5_2b_phi}\%$ of KL recovery on all six models and worsens KL on four.
    Instead, these biases hold downstream nonlinear MLP layers at their learned operating points, primarily rotating next-token logit directions on $6/7$ models.
    \item \textbf{Zero-cost conditional sparsity folding with real MLP speedup (Section~\ref{sec:sparsity}).}
    At $50\%$ CATS sparsity, $68\%\text{--}91\%$ of pruned entries are closed gates, and compensating them alone explains virtually all bias-compensation gain across all six models.
    While signed-gate pruning ($g \ge \tau$) backfires on every model due to the non-monotonic negative lobe of $\mathrm{SiLU}$ and $\mathrm{GeLU}$, our algebraic rewrite \textbf{CATS+MaskedFold} restores conditional pruned means without breaking matrix sparsity.
    Paired with a compact-index Triton decode kernel, it delivers $1.23\times$--$1.45\times$ real MLP-layer single-token decode speedup over dense cuBLAS on all $\ge 7\text{B}$ models ($1.48\times$ at 70B scale), matches unmodified dense reasoning accuracy ($80.8\%$ vs.\ $80.7\%$), and saves $273$ tokens per response over FLAP across all six reasoning suites.
    \item \textbf{Shared versus routed dissociation in MoE (Section~\ref{sec:moe}).}
    On 256-expert Qwen3.6-35B-A3B, cold-expert sample noise is negligible ($\res{moe_cold_mass_lt50}\%$ router mass).
    The always-active shared expert mirrors dense MLPs (one constant matches clean accuracy and length), whereas per-expert static replacement on routed experts drops pass@1 by $6.0$ points and adds $1{,}510$ tokens because dynamic router weights continually remix static biases.
\end{enumerate}

\section{Concepts, Decomposition, and Algebraic Folding}
\label{sec:method}

Our analysis and method rest on two exact algebraic identities: one that separates a closed-gate neuron into its constant mean, 1-bit switch, and continuous amplitude, and a second that folds conditional sparsity compensation into a sparse matrix multiply at zero extra matrix-multiplication cost.

\subsection{Closed-Gate Quadrants and Experimental Scope}
In a gated MLP at layer $\ell$, an input hidden vector $h_t \in \mathbb{R}^d$ at token $t$ produces gate and up projections $g_t = W_{\mathrm{gate}} h_t$ and $u_t = W_{\mathrm{up}} h_t \in \mathbb{R}^{d_{\mathrm{ff}}}$, intermediate activation $a_t = \sigma(g_t) \odot u_t$, and output $y_t = W_{\mathrm{down}} a_t \in \mathbb{R}^d$.
The signs of $(g_t, u_t)$ divide neurons into two open-gate quadrants ($Q_1$: $g \ge 0, u \ge 0$; $Q_2$: $g \ge 0, u < 0$) and two closed-gate quadrants ($Q_3$: $g < 0, u < 0$, where $a_t > 0$; $Q_4$: $g < 0, u > 0$, where $a_t < 0$).

In Sections~\ref{sec:sma} and~\ref{sec:cascade}, we focus our mechanistic dissection on $Q_3$ to connect directly with prior studies of third-quadrant reasoning disruption~\citep{tigges2026goodfireneurons}; Appendix~\ref{app:fisher} confirms that the paired negative quadrant $Q_4$ exhibits the same high static recoverability across architectures (for example, $77.4\%$ on MiniCPM5-2B and $63.5\%$ on Mistral-7B, matching $Q_3$).
In Section~\ref{sec:sparsity}, magnitude-based pruning naturally removes both quadrants together ($g < 0$, i.e., $Q_3 \cup Q_4$), so our conditional folding method compensates the entire closed-gate regime.

All primary interventions act on the deepest $40\%$ of layers $\mathcal{L}_{\mathrm{deep}} = \{\lfloor 0.6 L \rfloor, \dots, L-1\}$, where closed-gate activations act mainly as operating-point biases while early and middle layers participate directly in feature computation (depth controls appear in Appendix~\ref{app:sma8}).
We evaluate seven BF16 open-weight models across five independent families (specifications in Table~\ref{tab:models_gates}, Appendix~\ref{app:protocols}): MiniCPM5-2B, Qwen3.5-9B (hybrid Gated-DeltaNet), Qwen3-8B, Llama-3.1-8B-Instruct, Mistral-7B-Instruct-v0.3, Gemma-4-31B-It (sandwich-norm GeGLU; residual-scalar accounting in Appendix~\ref{app:proofs}), and Qwen3.6-35B-A3B (256-expert MoE).

\subsection{Separating Static Mean, Binary Switch, and Amplitude}
Let $m_t = \mathbf{1}[g_t < 0 \wedge u_t < 0] \in \{0,1\}^{d_{\mathrm{ff}}}$ indicate which neurons fall in $Q_3$ at token $t$.
Intuitively, any flickering $Q_3$ neuron is the sum of three parts: its long-run average ($S$), a binary on/off switch around that average ($M$), and the remaining continuous height variation when it is on ($A$).
Estimating three statistics per neuron on a disjoint calibration split (\textsc{Cal})---the firing probability $p = \mathbb{E}_{\mathrm{Cal}}[m_t]$, the conditional active height $\mu_+ = \mathbb{E}_{\mathrm{Cal}}[a_t \mid m_t = 1]$, and the unconditional mean $\mu = p \odot \mu_+$---yields an exact pointwise identity (orthogonality and variance proof in Proposition~\ref{prop:sma}, Appendix~\ref{app:proofs}):
\begin{equation}
\label{eq:sma}
a_t \odot m_t \;=\; \underbrace{\mu}_{S\text{ (static mean)}} \;+\; \underbrace{\mu_+ \odot (m_t - p)}_{M\text{ (1-bit switch)}} \;+\; \underbrace{(a_t - \mu_+) \odot m_t}_{A\text{ (amplitude)}}.
\end{equation}
Toggling $(S, M, A)$ on ($+$) or off ($-$) yields eight exact interventions (full table in Appendix~\ref{app:sma8}), four of which test our central question directly:
\textbf{$Q_3$ Zero} $(-S,-M,-A)$ deletes $Q_3$;
\textbf{Subtract Mean} $(-S,+M,+A) = a_t - \mu$ removes only the constant average while keeping all live dynamic variation;
\textbf{Pure Static} $(+S,-M,-A) = a_t(1-m_t) + \mu$ replaces $Q_3$ with an input-independent constant; and
\textbf{1-Bit Static} $(+S,+M,-A) = a_t(1-m_t) + \mu_+ \odot m_t$ keeps only one bit per neuron ($m_t$) times its fixed height $\mu_+$, discarding all continuous fluctuations $A$.
Turning all three on recovers the unmodified model to within $\le 3.3 \times 10^{-5}$ KL on every model.

\subsection{Zero-Extra-Matmul Conditional Sparsity Folding}
In training-free activation sparsity such as CATS~\citep{lee2024cats}, a binary keep mask $k_t = \mathbf{1}[|\sigma(g_t)| \ge \tau_\ell]$ zeroes the smallest $50\%$ of MLP activations before multiplying by $W_{\mathrm{down}}$, reducing weight memory traffic during decoding.
Because closed-gate activations are small, pruning removes mostly closed-gate neurons and shifts the layer's mean output.
Static FLAP compensation~\citep{an2024flap} repairs this shift by adding one unconditional bias $b^* = W_{\mathrm{down}}\mathbb{E}_{\mathrm{Cal}}[a_t \odot (1 - k_t)]$ to every token, giving $y_t^{\mathrm{FLAP}} = W_{\mathrm{down}}(a_t \odot k_t) + b^*$.
Its limitation is straightforward: FLAP adds the same bias whether a neuron was actually pruned ($k_t=0$) or kept ($k_t=1$), over-correcting kept neurons and under-correcting pruned ones.

Ideally, we want to substitute the conditional pruned mean $\mu^{\mathrm{pr}} = \mathbb{E}_{\mathrm{Cal}}[a_t \mid k_t = 0]$ \emph{only} on pruned entries ($k_t=0$), yet writing non-zero values into pruned positions would break the zero pattern entering $W_{\mathrm{down}}$.
A simple idea solves this cleanly: imagine adding $\mu^{\mathrm{pr}}$ to \emph{every} neuron (which reduces to a single fixed layer bias $b_{\mathrm{fold}} = W_{\mathrm{down}}\mu^{\mathrm{pr}}$ computed offline), and then subtracting $\mu^{\mathrm{pr}}$ back out on the kept neurons alone (MSE dominance over FLAP proved in Proposition~\ref{prop:fold}, Appendix~\ref{app:proofs}):
\begin{equation}
\label{eq:fold}
W_{\mathrm{down}}\!\bigl(a_t\!\odot\!k_t + \mu^{\mathrm{pr}}\!\odot\!(1\!-\!k_t)\bigr)
= W_{\mathrm{down}}\!\bigl((a_t\!-\!\mu^{\mathrm{pr}})\!\odot\!k_t\bigr) + b_{\mathrm{fold}}.
\end{equation}
The vector entering $W_{\mathrm{down}}$ retains the exact zero mask $k_t$, requiring zero extra matrix-multiplication FLOPs (\textbf{CATS+MaskedFold}).

\subsection{Benchmarks and Statistical Protocol}
All calibration statistics ($\mu, \mu_+, \tau_\ell, \mu^{\mathrm{pr}}, b^*$) are estimated strictly on disjoint calibration splits: $128$ prompts for MATH-500 mechanistic tests, and Wikitext-2 validation~\citep{merity2017wikitext} alone for all sparsity evaluations (zero task calibration).
We measure teacher-forced fidelity via full-vocabulary KL divergence and KL recovery $R_{\mathrm{KL}} = 1 - \mathrm{KL}_{\mathrm{int}}/\mathrm{KL}_{\mathrm{zero}}$ on held-out MATH-500~\citep{hendrycks2021math,lightman2024verify} ($N=100$) and Wikitext-2 test ($128 \times 512$ tokens).
To evaluate free-running reasoning without ceiling artifacts, all autoregressive benchmarks use high generation budgets ($32{,}768$ tokens on MATH-500 and MoE; $16{,}384$ on six non-math MMLU-Pro~\citep{wang2024mmlupro} disciplines; $4{,}096$ on greedy GSM8K~\citep{cobbe2021gsm8k}; $2{,}048$ on non-reasoning Llama-3.1-8B-Instruct), keeping unmodified baseline truncation at $0.0\%\text{--}6.0\%$ on every reasoning benchmark.
Confidence intervals and two-sided $p$-values use $10{,}000$-resample prompt-cluster bootstraps (stratified when pooled). Full details appear in Appendix~\ref{app:protocols}.

\section{Deep Closed Gates Carry One Bit}
\label{sec:sma}

\begin{figure*}[t]
    \centering
    \includegraphics[width=0.92\linewidth]{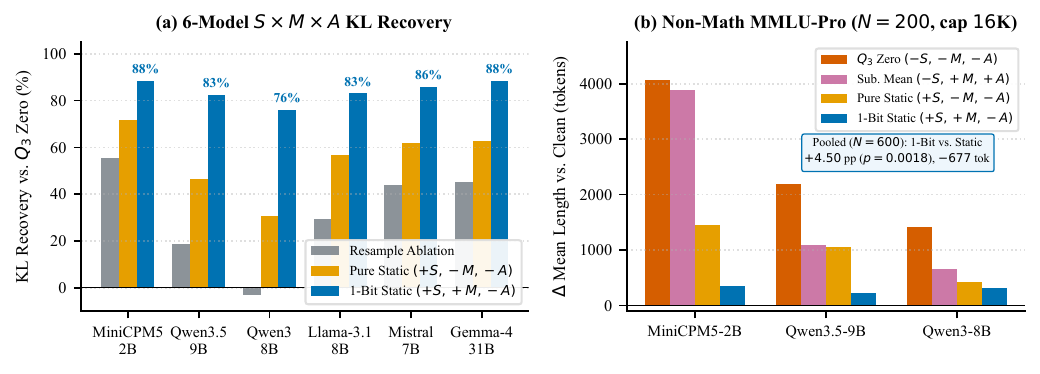}
    \caption{\textbf{The 1-bit minimal-signal law across architectures and non-math reasoning.} \emph{(a)} Teacher-forced full-vocabulary KL recovery ($N=100$ MATH-500) across six models (five families): pure constant replacement $(+S,-M,-A)$ leaves a large gap ($30.7\%\text{--}71.8\%$), whereas retaining only the 1-bit firing mask $M$ times fixed amplitude $\mu_+$ ($(+S,+M,-A)$) recovers $\res{sma_qwen3_8b_r_1bit}\%\text{--}\res{sma_minicpm5_2b_r_1bit}\%$ on every model, far exceeding Resample Ablation. \emph{(b)} Low-truncation non-math MMLU-Pro free generation ($N=200$, cap $16{,}384$, Clean trunc $2\%\text{--}6\%$): subtracting only the constant mean $(-S,+M,+A)$ reproduces $73.7\%$ of $Q_3$-zero length inflation, while 1-bit static replacement outperforms pure static replacement by $+4.50$ pp pass@1 ($p=0.0018$) and $-677$ tokens ($p<10^{-3}$).}
    \label{fig:sma_nonmath}
\end{figure*}

\begin{table*}[t]
\centering
\caption{\textbf{The 1-bit minimal-signal law across six dense, hybrid, and GeGLU models (five families).} Left: teacher-forced full-vocabulary KL on $N=100$ held-out MATH-500 traces comparing $Q_3$ zeroing ($\mathrm{KL}_{\mathrm{zero}}$), mean subtraction $(-S,+M,+A)$ as \% of $\mathrm{KL}_{\mathrm{zero}}$, pure static replacement $(+S,-M,-A)$, \textbf{1-bit binary-gated static replacement} $(+S,+M,-A)$, mask gain $\Delta_M$, Resample Ablation, and calibration-trained Optimal Ablation (OA; omitted on 31B for memory). Right: autoregressive 1{,}024-token generation ($N=100\times 2$ paired rollouts) scored by unmodified clean-model NLL (Clean / Static / \textbf{1-Bit} / Zero) with two-sided paired bootstrap $p$-values for 1-Bit outperforming Static.}
\label{tab:sma_abridge}
\setlength{\tabcolsep}{3.5pt}
\footnotesize
\begin{tabular}{lrrrrrrrrcc}
\toprule
Model & $\mathrm{KL}_{\mathrm{zero}}$ & Sub.\ Mean & Pure Stat. & \textbf{1-Bit Stat.} & $\Delta_M$ (pp) & Resamp. & OA & Autoreg.\ NLL (Cl / St / \textbf{1-Bit} / Z) & $p_{\text{1B}>\text{St}}$ \\
\midrule
MiniCPM5-2B & 0.1153 & 81.0\% & 71.8\% & \textbf{88.5\%} & +16.7 & 55.5\% & 8.5\% & 0.495 / 0.520 / \textbf{0.509} / 1.050 & 0.0044 \\
Qwen3.5-9B & 0.0308 & 60.3\% & 46.7\% & \textbf{82.6\%} & +35.9 & 18.6\% & -130.2\% & 0.225 / 0.241 / \textbf{0.233} / 0.360 & 0.033 \\
Qwen3-8B & 0.0584 & 76.1\% & 30.7\% & \textbf{76.0\%} & +45.3 & -3.0\% & -18.8\% & 0.131 / 0.184 / \textbf{0.148} / 0.216 & $<\!10^{-3}$ \\
Llama-3.1-8B & 0.0965 & 58.2\% & 56.6\% & \textbf{83.1\%} & +26.5 & 29.3\% & -303.5\% & --- & --- \\
Mistral-7B & 0.1693 & 59.3\% & 61.9\% & \textbf{85.8\%} & +23.9 & 43.7\% & -394.3\% & --- & --- \\
Gemma-4-31B & 0.0514 & 99.0\% & 62.6\% & \textbf{88.5\%} & +25.8 & 45.1\% & --- & 0.116 / 0.129 / \textbf{0.115} / 0.176 & $<\!10^{-3}$ \\
\bottomrule
\end{tabular}
\end{table*}

We first apply the $S \times M \times A$ factorization (Eq.~\ref{eq:sma}) to determine how much of deep $Q_3$'s effect comes from its static mean, its binary firing switch, and its continuous amplitude.

\subsection{Pure Constants Fall Short; One Bit Closes the Gap}
Table~\ref{tab:sma_abridge} and Figure~\ref{fig:sma_nonmath}(a) show the decomposition across all six dense, hybrid, and GeGLU models on held-out MATH-500 traces ($N=100$).

First, the static mean $S$ is necessary, yet an input-independent constant leaves a wide gap.
Subtracting only $\mu$ via $(-S,+M,+A)$, while keeping all live dynamic switches and amplitude fluctuations, already reproduces $\res{sma_llama3_1_8b_r_minusS}\%\text{--}\res{sma_gemma4_31b_r_minusS}\%$ of $Q_3$-zero's distributional shift.
Putting only that constant back via Pure Static $(+S,-M,-A)$ recovers just $\res{sma_qwen3_8b_r_stat}\%$ of KL on Qwen3-8B and $\res{sma_qwen3_5_9b_r_stat}\%$ on Qwen3.5-9B, peaking at $\res{sma_minicpm5_2b_r_stat}\%$ on MiniCPM5-2B.
The same gap appears on Wikitext-2 prose: even though math-calibrated and Wikitext-calibrated $Q_3$ means align closely ($\cos = \res{gatec_gemma4_31b_cos_mw}\text{--}\res{gatec_mistral_7b_v03_cos_mw}$), pure constant replacement falls short of preserving full-vocabulary distributions on all six models.

Second, restoring only the 1-bit firing mask $M$ closes this gap across every architecture.
Multiplying the binary mask $m_t$ by the fixed conditional height $\mu_+$ (discarding all continuous amplitude variation $A$) raises KL recovery by $\res{sma_minicpm5_2b_dm_pp}$ to $\res{sma_qwen3_8b_dm_pp}$ percentage points, reaching \textbf{$\res{sma_qwen3_8b_r_1bit}\%\text{--}\res{sma_minicpm5_2b_r_1bit}\%$} on all six models.
This follows naturally from the geometry of the negative lobe: because $|\mathrm{SiLU}(g)| \le 0.2785$ and $|\mathrm{GeLU}_{\tanh}(g)| \le 0.1700$ cap how much an active $Q_3$ neuron's height can vary, the binary on/off switch carries far more variance than continuous fluctuations (Appendix~\ref{app:proofs}).
Consistent with this, 1-bit static replacement outperforms both cross-prompt Resample Ablation~\citep{chan2022causalscrubbing} and gradient-trained Optimal Ablation~\citep{li2024optimalablation}, which overfits calibration prompts on four of five SwiGLU models (Table~\ref{tab:sma_abridge}).

\subsection{Autoregressive Fidelity and Non-Math Generalization}
Both short-horizon and full-length generation confirm that this 1-bit law carries over to free-running decoding.
On fixed 1{,}024-token paired rollouts scored by the unmodified model's NLL (Table~\ref{tab:sma_abridge}, right), 1-bit static replacement stays significantly closer to clean trajectories than pure static replacement on \textbf{all four reasoning models} ($p \le 0.033$ on each).
On Gemma-4-31B-It, zeroing $Q_3$ also causes reflection-token density to rise $2.74\times$ ($0.99 \to 2.72$ per 1K tokens), which 1-bit replacement restores to $0.98$.

\begin{table}[t]
\centering
\caption{\textbf{Low-truncation non-math reasoning (MMLU-Pro, $N=200$, six disciplines, cap $16{,}384$) and zero presence-penalty control (bottom, cap $32{,}768$).} Baseline truncation stays at $2.0\%\text{--}6.0\%$. Subtracting only the constant mean $\mu$ reproduces $73.7\%$ of $Q_3$-zero length inflation (pooled $N=600$: $+1{,}884$ vs.\ $+2{,}555$ tokens, $p<10^{-3}$), while 1-bit static replacement outperforms pure static replacement by \textbf{$+4.50$ pp pass@1} ($p=0.0018$), \textbf{$-676.6$ tokens} ($p<10^{-3}$), and $-5.00$ pp truncation ($p<10^{-3}$), matching Clean pass@1 ($p=0.480$).}
\label{tab:nonmath_sma}
\setlength{\tabcolsep}{2.2pt}
\scriptsize
\resizebox{\linewidth}{!}{%
\begin{tabular}{llrrrrr}
\toprule
Model & Intervention & Pass@1 & Len & $\Delta$Len & Trunc & Refl/1K \\
\midrule
MiniCPM5-2B & Clean $(+S,+M,+A)$ & 74.0\% & 5346 & --- & 5.0\% & 11.12 \\
 & $Q_3$ Zero $(-S,-M,-A)$ & 44.5\% & 9404 & +4058 & 31.5\% & 14.84 \\
 & Subtract Mean $(-S,+M,+A)$ & 47.5\% & 9238 & +3892 & 32.0\% & 13.63 \\
 & Pure Static $(+S,-M,-A)$ & 65.0\% & 6798 & +1452 & 16.0\% & 11.68 \\
 & \textbf{1-Bit Static $(+S,+M,-A)$} & \textbf{72.0\%} & \textbf{5703} & +358 & 8.0\% & 11.46 \\
\midrule
Qwen3.5-9B & Clean $(+S,+M,+A)$ & 85.0\% & 6870 & --- & 6.0\% & 4.46 \\
 & $Q_3$ Zero $(-S,-M,-A)$ & 69.0\% & 9067 & +2197 & 23.5\% & 3.91 \\
 & Subtract Mean $(-S,+M,+A)$ & 76.5\% & 7963 & +1093 & 13.5\% & 4.51 \\
 & Pure Static $(+S,-M,-A)$ & 78.0\% & 7919 & +1049 & 13.0\% & 3.75 \\
 & \textbf{1-Bit Static $(+S,+M,-A)$} & \textbf{84.5\%} & \textbf{7104} & +234 & 7.0\% & 4.08 \\
\midrule
Qwen3-8B & Clean $(+S,+M,+A)$ & 76.5\% & 4727 & --- & 2.0\% & 17.90 \\
 & $Q_3$ Zero $(-S,-M,-A)$ & 75.5\% & 6137 & +1410 & 6.0\% & 16.49 \\
 & Subtract Mean $(-S,+M,+A)$ & 78.5\% & 5394 & +667 & 2.5\% & 15.74 \\
 & Pure Static $(+S,-M,-A)$ & 76.0\% & 5161 & +433 & 3.0\% & 18.50 \\
 & \textbf{1-Bit Static $(+S,+M,-A)$} & \textbf{76.0\%} & \textbf{5040} & +313 & 2.0\% & 18.41 \\
\midrule
Qwen3.5-9B & Clean (MATH-500, $N=100$, PP$=0$) & 90.0\% & 9684 & --- & 3.0\% & 2.55 \\
 & $Q_3$ Zero (PP$=0$) & 73.0\% & 14205 & +4521 & 17.0\% & 2.84 \\
 & Pure Static $(+S,-M,-A)$ (PP$=0$) & 86.0\% & 10793 & +1108 & 8.0\% & 2.27 \\
 & \textbf{1-Bit Static $(+S,+M,-A)$ (PP$=0$)} & \textbf{86.0\%} & \textbf{10442} & +758 & 6.0\% & 2.26 \\
\bottomrule
\end{tabular}}
\end{table}

To test whether closed-gate regulation extends beyond mathematics and decoding penalties, Table~\ref{tab:nonmath_sma} and Figure~\ref{fig:sma_nonmath}(b) evaluate free generation across six non-math MMLU-Pro disciplines (physics, chemistry, biology, law, philosophy, and computer science; $N=200$ per model, $16{,}384$-token cap, zero presence penalty, baseline truncation $2.0\%\text{--}6.0\%$).
With ceiling truncation removed, both halves of the dissociation stand out clearly:
subtracting only the constant mean $\mu$ inflates length by $\res{p3nm_ms_len}$ tokens across the three reasoning models ($N=600$, $p<10^{-3}$), reproducing \textbf{$\res{p3nm_ms_share}\%$} of $Q_3$-zero's length surge and causing an $\res{p3nm_ms_acc}$-point pass@1 drop ($p<10^{-3}$).
Pure static replacement still loses $\res{p3nm_ps_acc}$ points pass@1 and adds $\res{p3nm_ps_len}$ tokens, whereas 1-bit replacement matches clean accuracy ($p=\res{p3nm_sm_acc_vs_cl_p}$), beating pure static by \textbf{$\res{p3nm_sm_vs_ps_acc}$ percentage points} ($p=\res{p3nm_sm_vs_ps_acc_p}$) and cutting length drift by \textbf{$677$ tokens} ($p<10^{-3}$).
A zero-presence-penalty MATH-500 control on Qwen3.5-9B (Table~\ref{tab:nonmath_sma}, bottom) confirms that $Q_3$-zero's $+4{,}521$-token expansion and $-17.0$-point drop persist without presence penalties, with 1-bit replacement again staying closer to clean length and truncation than pure static replacement.

\section{How Closed Gates Act: Downstream MLP Cascades}
\label{sec:cascade}

\begin{figure*}[t]
    \centering
    \includegraphics[width=0.92\linewidth]{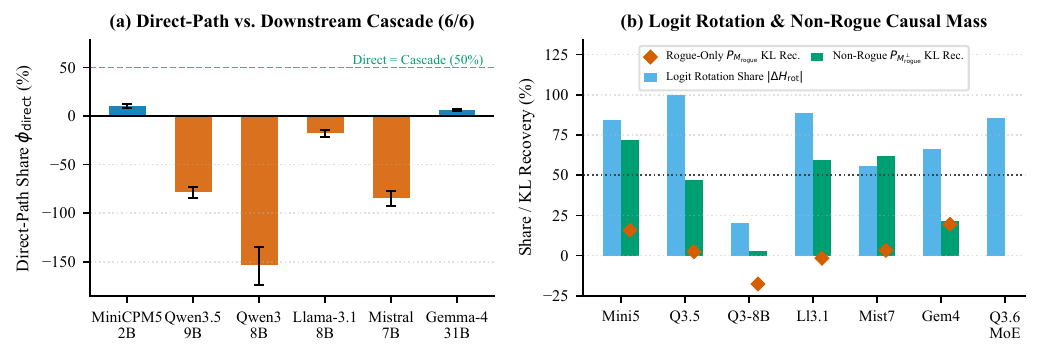}
    \caption{\textbf{Downstream MLP cascade dominance and testing the null-space temperature hypothesis.} \emph{(a)} Direct-path fraction $\phi_{\mathrm{direct}}$ with 95\% prompt-cluster CIs across six models: injecting summed deep $Q_3$ biases directly before the final norm explains $\le \res{m1_minicpm5_2b_phi}\%$ of static KL recovery on all six models and is \emph{negative} (worsening KL beyond zeroing) on four. \emph{(b)} Cutoff-free logit-polar Shapley rotation share $|\Delta H_{\mathrm{rot}}|/(|\Delta H_{\mathrm{rot}}|+|\Delta H_{\mathrm{scale}}|)$ dominates norm scaling on $6/7$ models (all except Qwen3-8B), and causal subspace injection confirms that non-rogue coordinates ($P_{M_{\mathrm{rogue}}^\perp}$) carry far more KL recovery than rogue coordinates ($P_{M_{\mathrm{rogue}}}$) on $5/6$ models.}
    \label{fig:cascade_m0}
\end{figure*}

If a single bit multiplying a small constant in the deepest layers recovers up to $88.5\%$ of the output distribution, how does such a modest signal exert so much leverage over the final logits?
The most intuitive guess is a \emph{direct-path} mechanism: each deep layer adds a small bias to the residual stream that travels straight to the final layer norm, either nudging logits linearly or contracting RMSNorm's denominator via high-variance ``rogue'' dimensions to sharpen logits like a uniform temperature knob~\citep{stolfo2024confidence,sun2024massive}.
Testing this directly shows that the opposite happens: very little travels straight to the output head, and almost the entire effect flows through downstream nonlinear MLP cascades.

\subsection{Same-Position Downstream MLP Cascades Dominate Direct Writes}
To separate direct writes from downstream propagation, we compare four matched causal conditions on $N=100$ MATH-500 traces:
\textbf{Zero} deletes $Q_3$ across $\mathcal{L}_{\mathrm{deep}}$;
\textbf{Direct} deletes $Q_3$ across $\mathcal{L}_{\mathrm{deep}}$ and injects the exact summed bias $\sum_{\ell \in \mathcal{L}_{\mathrm{deep}}} c_\ell b_\ell$ immediately before the final RMSNorm so no downstream layer sees it;
\textbf{Layerwise} injects each layer's bias $b_\ell$ in place at layer $\ell$, permitting full downstream propagation; and
\textbf{Frozen-Past} runs \textbf{Layerwise} while freezing strictly past positions ($s < t$) of attention keys/values (or incoming Gated-DeltaNet states) to \textbf{Zero}, separating same-position downstream MLP cascades from cross-position attention cascades.

As shown in Figure~\ref{fig:cascade_m0}(a) and Table~\ref{tab:m0_m1} (Appendix~\ref{app:mech}), the direct-path share $\phi_{\mathrm{direct}} = (\mathrm{KL}_{\mathrm{Zero}} - \mathrm{KL}_{\mathrm{Direct}})/(\mathrm{KL}_{\mathrm{Zero}} - \mathrm{KL}_{\mathrm{Layerwise}})$ is at most \textbf{$\res{m1_minicpm5_2b_phi}\%$ on all six models}, and turns strictly \emph{negative} on four of six ($\res{m1_llama3_1_8b_phi}\%$ to $\res{m1_qwen3_8b_phi}\%$): injecting the bias only at the output end makes the distribution worse than deleting $Q_3$.
Splitting the cascade via \textbf{Frozen-Past} shows that same-position downstream MLP cascades carry the majority of recovery on $5/6$ models, while Gemma-4-31B exhibits a larger cross-position attention contribution.
Because nonlinear downstream cascades amplify and transform these biases, a zero-parameter linear direct-path Fisher model fails global calibration across 58 neuron subsets on all six models (Table~\ref{tab:fisher58}, Appendix~\ref{app:fisher}), even though closed-gate quadrants ($Q_3, Q_4$) remain far more statically recoverable than open-gate quadrants ($Q_1, Q_2$).
Deep closed-gate biases operate by holding subsequent MLP layers at their learned operating points, directly explaining adjacent-layer cancellation~\citep{dam2026closedgates}.

\subsection{Logit Rotation Dominates Temperature Scaling}
Any change in output entropy arises from two geometric operations: scaling the length of the logit vector $\|z_t\|_2$ (acting like a uniform softmax temperature knob) or rotating its unit direction $\hat{z}_t = z_t/\|z_t\|_2$ (re-ranking candidate tokens).
We apply an exact two-way \emph{logit-polar Shapley decomposition} ($\Delta H_t = \Delta H_{\mathrm{scale}} + \Delta H_{\mathrm{rot}}$) alongside causal injection of high-variance rogue residual coordinates ($M_{\mathrm{rogue}}$, where $\mathbb{E}[h_i^2] > 25\,\mathrm{median}$) versus their non-rogue complement ($M_{\mathrm{rogue}}^\perp$).

Figure~\ref{fig:cascade_m0}(b) shows that a single inverse-temperature mechanism does not hold universally.
On \textbf{$6/7$ models} (every model except Qwen3-8B), logit direction rotation dominates norm scaling ($\res{m0_mistral_7b_v03_rot_pct}\%\text{--}\res{m0_qwen3_5_9b_rot_pct}\%$, including $\res{moe_m0_rot_pct}\%$ on 256-expert Qwen3.6-35B-A3B).
Injecting rogue coordinates alone recovers at most $\res{m0_gemma4_31b_pmrogue_kl}\%$ of static KL on $5/6$ models (and is negative on Llama-3.1 and Qwen3-8B), whereas non-rogue coordinates recover $\res{m0_qwen3_5_9b_pmrogue_perp_kl}\%\text{--}\res{m0_minicpm5_2b_pmrogue_perp_kl}\%$ across all SwiGLU models besides Qwen3-8B.
\textbf{Qwen3-8B is the sole scale-dominant exception} ($79.4\%$ scale vs.\ $\res{m0_qwen3_8b_rot_pct}\%$ rotation), yet neither $P_{M_{\mathrm{rogue}}}$ nor $P_{M_{\mathrm{rogue}}^\perp}$ alone recovers its KL.
Inverse-temperature confidence regulation~\citep{stolfo2024confidence} is thus a model-specific realization, while across architectures closed gates steer next-token preferences through downstream cascades (entropy-matched lexical controls appear in Appendix~\ref{app:mech}).

\section{Closed-Gate Dominance and Zero-Matmul Sparsity Folding}
\label{sec:sparsity}

\begin{figure*}[t]
    \centering
    \includegraphics[width=0.92\linewidth]{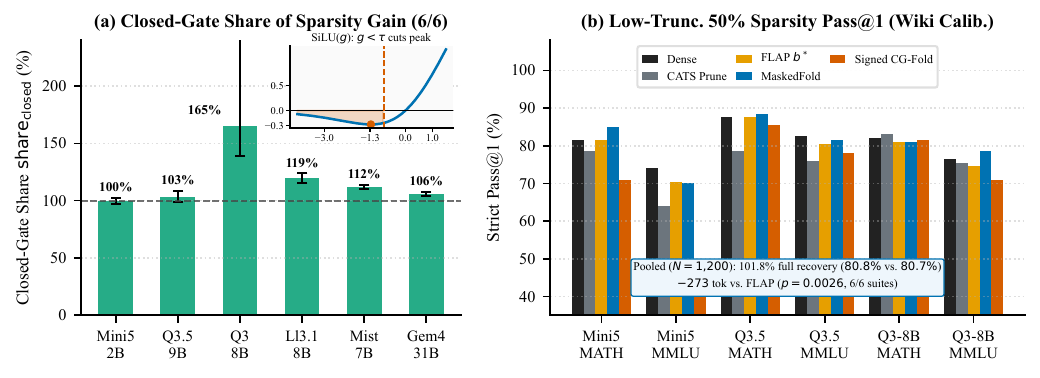}
    \caption{\textbf{Closed-gate dominance in $50\%$ CATS activation sparsity and low-truncation end-to-end recovery.} \emph{(a)} Closed-gate cells ($g<0$) account for $\res{gd_minicpm5_2b_share_cl}\%\text{--}\res{gd_qwen3_8b_share_cl}\%$ of $50\%$ CATS bias-compensation gains across all six models (all 1-sided 95\% LBs $\ge \res{gd_minicpm5_2b_share_cl_lb}\%$). \emph{Inset}: because $\mathrm{SiLU}(g)$ is non-monotonic on $g<0$, naive signed-gate pruning ($g<\tau$, \texttt{CG-Fold}) prunes the $-0.2785$ peak while keeping near-zero units around $g\approx 0$. \emph{(b)} Low-truncation end-to-end $50\%$ deep-$40\%$ sparsity strict pass@1 across six reasoning suites (zero-shot Wikitext-2 calibration; Dense trunc $0.0\%\text{--}5.5\%$): \textbf{CATS+MaskedFold} matches unmodified Dense accuracy ($80.8\%$ vs.\ $80.7\%$, recovering $101.8\%$ of the pruning drop) while saving $273$ tokens over FLAP $b^*$ ($p=0.0026$, $6/6$ suites).}
    \label{fig:sparsity_e2e}
\end{figure*}

\begin{table*}[t]
\centering
\caption{\textbf{Closed-gate dominance and bias compensation under 50\% deep-40\% CATS sparsity across six models.} All thresholds and conditional means are calibrated strictly on disjoint Wikitext-2 validation passages. Closed-gate cells ($g<0$) make up $67.5\%\text{--}91.1\%$ of pruned entries and explain $\mathrm{share}_{\mathrm{closed}} = 99.5\%\text{--}164.7\%$ of total compensation gain (comparing full MaskedFold against \emph{Cl-Only}, a diagnostic oracle compensating only pruned closed-gate cells). Zero-extra-matmul \textbf{CATS+MaskedFold} beats FLAP $b^*$ on \textbf{6/6 models} on Wikitext-2 KL ($p\le 0.0004$) and \textbf{5/5 SwiGLU models} on MATH-500 KL, whereas signed \texttt{CG-Fold} ($g\ge\tau$) fails on 6/6 models. $^\dagger$Raw non-chat Wikitext-2 is out-of-distribution for instruction-tuned Gemma-4-31B-It. $^\ddagger$Wrapping the same general Wikipedia passages in Gemma-4's official chat template brings Dense PPL into distribution ($45.18$), confirms $91.1\%$ closed-gate pruning and $105.8\%$ NLL ($100.7\%$ KL) closed-gate compensation share, and preserves MaskedFold's significant Wikitext KL advantage over FLAP ($0.0598$ vs.\ $0.0646$, $p<10^{-3}$).}
\label{tab:sparsity_tf}
\setlength{\tabcolsep}{2.6pt}
\scriptsize
\resizebox{\textwidth}{!}{%
\begin{tabular}{lrrccc}
\toprule
Model & Closed\% & $\mathrm{share}_{\mathrm{closed}}$ [95\% LB] & Wiki-2 PPL (Den / Pr / FLAP / \textbf{MFold} / Cl-Only / CG) & Wiki KL (FLAP / \textbf{MFold}) & MATH-500 KL (Pr / FLAP / \textbf{MFold} / CG) \\
\midrule
MiniCPM5-2B & 67.5\% & 99.5\% [97.2] & 18.58 / 20.24 / 19.47 / \textbf{19.31} / 19.32 / 21.90 & 0.0672 / \textbf{0.0554} & 0.0461 / 0.0228 / \textbf{0.0187} / 0.0854 \\
Qwen3.5-9B & 87.0\% & 102.9\% [99.4] & 9.84 / 10.42 / 10.16 / \textbf{10.14} / 10.12 / 10.75 & 0.0513 / \textbf{0.0459} & 0.0236 / 0.0111 / \textbf{0.0105} / 0.0255 \\
Qwen3-8B & 83.8\% & 164.7\% [142.0] & 12.78 / 12.80 / 12.63 / \textbf{12.73} / 12.65 / 13.45 & 0.0570 / \textbf{0.0499} & 0.0549 / 0.0310 / \textbf{0.0292} / 0.0929 \\
Llama-3.1-8B & 68.8\% & 119.4\% [115.9] & 9.44 / 9.85 / 9.63 / \textbf{9.60} / 9.57 / 14.39 & 0.0552 / \textbf{0.0510} & 0.0237 / 0.0147 / \textbf{0.0136} / 0.1426 \\
Mistral-7B & 79.0\% & 111.9\% [110.7] & 7.64 / 8.91 / 8.03 / \textbf{8.06} / 7.97 / 9.20 & 0.0645 / \textbf{0.0628} & 0.1001 / 0.0445 / \textbf{0.0400} / 0.1502 \\
Gemma-4-31B & 90.9\% & 105.9\% [104.6] & 8492$^\dagger$ / 124854$^\dagger$ / 18697$^\dagger$ / \textbf{15824}$^\dagger$ / 13060$^\dagger$ / 23417$^\dagger$ & 0.4142 / \textbf{0.3670} & 0.0147 / 0.0073 / \textbf{0.0080} / 0.0375 \\
\midrule
Gemma-4-31B (Chat Wiki)$^\ddagger$ & 91.1\% & 105.8\% [104.3] & 45.18 / 56.59 / 47.98 / \textbf{48.37} / 47.93 / 48.34 & 0.0646 / \textbf{0.0598} & 0.0177 / 0.0087 / \textbf{0.0092} / 0.0391 \\
\bottomrule
\end{tabular}}
\end{table*}

Once we recognize that deep closed-gate neurons supply a 1-bit operating-point bias, the failure mode of magnitude-based activation pruning comes into focus: pruning removes mostly closed gates, stripping away that bias, and folding conditional pruned means via Eq.~\eqref{eq:fold} repairs the damage while accelerating single-token MLP decoding.

\subsection{Closed Gates Drive Nearly All Bias-Compensation Gain}
Under $50\%$ deep-$40\%$ CATS gate-magnitude pruning (calibrated strictly on Wikitext-2 validation), \textbf{$\res{p2tf_minicpm5_2b_closed_pruned}\%\text{--}\res{p2tf_gemma4_31b_closed_pruned}\%$ of all pruned entries are closed-gate ($g < 0$)} (Table~\ref{tab:sparsity_tf}).
To measure how much of bias repair comes specifically from these closed-gate units, we compare full conditional compensation (\textbf{MaskedFold}, Eq.~\ref{eq:fold}) against a diagnostic oracle (\emph{Cl-Only}) that restores conditional means only on pruned closed-gate cells while leaving pruned open-gate cells at zero.

Across all six models, closed-gate cells account for \textbf{$\res{gd_minicpm5_2b_share_cl}\%\text{--}\res{gd_qwen3_8b_share_cl}\%$} of total compensation gain (Figure~\ref{fig:sparsity_e2e}a; all one-sided 95\% lower bounds $\ge \res{gd_minicpm5_2b_share_cl_lb}\%$).
On four of six models this share exceeds $100\%$ because compensating only closed-gate cells yields better Wikitext-2 perplexity than full compensation ($5/6$ models): pruned open-gate units carry high variance (replacing them with an average injects noise), whereas low-variance closed-gate units supply virtually all compensable bias.
Wrapping the same Wikitext-2 passages in Gemma-4's official chat template confirms that this dominance holds cleanly in distribution: dense perplexity drops to $\res{g4c_wiki_dense_ppl}$, closed gates still comprise $\res{g4c_closed_pruned}\%$ of pruned cells and explain $\res{g4c_share_nll}\%$ of NLL recovery ($\res{g4c_share_kl}\%$ of KL), and \textbf{CATS+MaskedFold} still outperforms FLAP on Wikipedia KL ($\res{g4c_wiki_mfold_kl}$ vs.\ $\res{g4c_wiki_flap_kl}$, $p<10^{-3}$; Table~\ref{tab:sparsity_tf}, bottom).
Comparisons with post-multiplication $|a_t|$ pruning (TEAL) and $40\%$ CATS appear in Appendix~\ref{app:protocols}.

\subsection{Why Signed-Gate Pruning Backfires}
If closed gates drive nearly all compensation, an intuitive shortcut is \emph{signed-gate pruning} (\texttt{CG-Fold}), replacing $|\sigma(g_t)| \ge \tau_\ell$ with a signed cutoff $g_t \ge \tau_\ell^{\mathrm{CG}}$ so that $98\%\text{--}100\%$ of pruned entries are closed gates.
In practice, this shortcut backfires on \textbf{all six teacher-forced models and all eight end-to-end benchmarks} (Tables~\ref{tab:sparsity_tf}--\ref{tab:sparsity_e2e}).
Because $\mathrm{SiLU}(g)$ and $\mathrm{GeLU}_{\tanh}(g)$ dip and turn back toward zero on $g < 0$ (Figure~\ref{fig:sparsity_e2e}a, inset), cutting at $g < \tau^{\mathrm{CG}} \approx -0.8$ discards the strongest closed-gate activations near the $-0.2785$ peak ($g \approx -1.28$) while retaining near-zero activations near $g \approx 0$.
Magnitude-gated CATS avoids this trap while still isolating $68\%\text{--}91\%$ closed-gate cells.

\subsection{Fidelity and Zero-Loss End-to-End Reasoning Recovery}
On teacher-forced evaluation using identical Wikitext-2 calibration (Table~\ref{tab:sparsity_tf}), \textbf{CATS+MaskedFold} beats FLAP $b^*$ on \textbf{$6/6$ models on Wikitext-2 KL} ($p \le 0.0004$ on all six) and \textbf{$5/5$ SwiGLU models on MATH-500 KL} (all 95\% lower bounds $> 0$), while improving Wikitext-2 perplexity on $4/6$ models (with narrow ties on Qwen3-8B and Mistral-7B, and FLAP holding a small edge on Gemma-4 MATH-500 KL).

\begin{table*}[t]
\centering
\caption{\textbf{Low-truncation end-to-end 50\% deep-40\% CATS sparsity free generation with zero-shot Wikitext-2 calibration ($N=200$ per benchmark).} Reasoning models use high budgets ($32{,}768$ on MATH-500; $16{,}384$ on MMLU-Pro; Dense truncation $0.0\%\text{--}5.5\%$); non-reasoning Llama-3.1-8B uses cap $2{,}048$. Uncompensated 50\% pruning drops reasoning pass@1 by $-4.75$ pp and inflates mean length by $+1{,}925$ tokens ($p<10^{-3}$). \textbf{CATS+MaskedFold} achieves \textbf{101.8\% full zero-loss accuracy recovery} ($80.75\%$ vs.\ Dense $80.67\%$, $p=0.962$; $+4.83$ pp vs.\ Prune, $p<10^{-3}$; $+1.50$ pp vs.\ FLAP, $p=0.071$) and cuts length drift relative to FLAP on \textbf{all 6/6 reasoning suites} ($-273.0$ tokens, $p=0.0026$; $-212.8$ tokens across all 8 suites, $p=0.0020$). Signed \texttt{CG-Fold} collapses ($-8.17$ pp, $p<10^{-3}$).}
\label{tab:sparsity_e2e}
\setlength{\tabcolsep}{3.0pt}
\scriptsize
\resizebox{\textwidth}{!}{%
\begin{tabular}{llcccccc}
\toprule
Model & Benchmark & Dense (Trunc\%) & CATS Prune (Len) & FLAP $b^*$ (Len) & \textbf{MaskedFold} (Len) & \texttt{CG-Fold} & MF$-$FLAP pp / $\Delta$Len \\
\midrule
MiniCPM5-2B & MATH-500 & 81.5\% (3.0\%) & 78.5\% (7104) & 81.5\% (6307) & \textbf{85.0\%} (\textbf{5868}) & 71.0\% & +3.5 / -439 \\
MiniCPM5-2B & MMLU-Pro & 74.0\% (5.0\%) & 64.0\% (7165) & 70.5\% (5937) & \textbf{70.0\%} (\textbf{5754}) & 48.0\% & -0.5 / -182 \\
Qwen3.5-9B & MATH-500 & 87.5\% (3.0\%) & 78.5\% (13403) & 87.5\% (10657) & \textbf{88.5\%} (\textbf{10274}) & 85.5\% & +1.0 / -383 \\
Qwen3.5-9B & MMLU-Pro & 82.5\% (5.5\%) & 76.0\% (8523) & 80.5\% (7128) & \textbf{81.5\%} (\textbf{7119}) & 78.0\% & +1.0 / -9 \\
Qwen3-8B & MATH-500 & 82.0\% (0.0\%) & 83.0\% (6920) & 81.0\% (6250) & \textbf{81.0\%} (\textbf{5813}) & 81.5\% & +0.0 / -437 \\
Qwen3-8B & MMLU-Pro & 76.5\% (2.0\%) & 75.5\% (5656) & 74.5\% (5203) & \textbf{78.5\%} (\textbf{5015}) & 71.0\% & +4.0 / -188 \\
Llama-3.1-8B & MATH-500 & 38.5\% (11.5\%) & 44.0\% (697) & 38.0\% (808) & \textbf{36.0\%} (\textbf{738}) & 23.5\% & -2.0 / -69 \\
Llama-3.1-8B & MMLU-Pro & 39.0\% (8.5\%) & 48.0\% (591) & 44.5\% (591) & \textbf{44.5\%} (\textbf{596}) & 25.0\% & +0.0 / +5 \\
\midrule
\multicolumn{2}{l}{\emph{Stratified pooled: 3 reasoning ($N=1{,}200$)}} & 80.7\% & 75.9\% & 79.2\% & \textbf{80.8\%} (101.8\% rec.) & 72.5\% & \textbf{+1.50} (0.071) / \textbf{-273} (0.0026) \\
\multicolumn{2}{l}{\emph{Stratified pooled: all 4 models ($N=1{,}600$)}} & \multicolumn{5}{c}{MFold $-$ Prune: \textbf{+4.83 pp} on reasoning ($p<10^{-3}$); Trunc $\Delta$ vs.\ FLAP: -1.31 pp ($p=0.052$)} & +0.88 / \textbf{-213} (0.0020) \\
\bottomrule
\end{tabular}}
\end{table*}

Table~\ref{tab:sparsity_e2e} and Figure~\ref{fig:sparsity_e2e}(b) evaluate free generation on MATH-500 ($N=200$, cap $32{,}768$) and non-math MMLU-Pro ($N=200$, cap $16{,}384$) using thresholds and means calibrated solely on Wikitext-2 (dense truncation $0.0\%\text{--}5.5\%$).
On all three reasoning models, uncompensated $50\%$ CATS pruning mirrors $Q_3$ zeroing: reflection density rises ($\res{p3e2e_r_pr_refl}$ per 1K tokens), chains lengthen by \textbf{$\res{p3e2e_r_pr_len}$ tokens}, and strict pass@1 falls by \textbf{$\res{p3e2e_r_pr_drop}$ percentage points} (all $p<10^{-3}$).
Consistent with its strict MSE advantage over FLAP (Proposition~\ref{prop:fold}), \textbf{CATS+MaskedFold} closes the accuracy gap with the unmodified dense model completely (\textbf{$\res{p3e2e_r_mf_acc}\%$} vs.\ dense $\res{p3e2e_r_dense_acc}\%$, $p=\res{p3e2e_r_mf_dn_acc_p}$, recovering $\res{p3e2e_r_mf_rec}\%$ of the pruning drop) and eliminates FLAP's residual verbosity on \textbf{all $6/6$ reasoning suites}, saving \textbf{$273$ tokens} per response ($p=\res{p3e2e_r_mf_fl_len_p}$; $213$ tokens across all eight suites including Llama-3.1-8B, $p=\res{p3e2e_all_mf_fl_len_p}$), alongside a $+1.50$-point pass@1 edge over FLAP ($p=\res{p3e2e_r_mf_fl_acc_p}$).
By contrast, \texttt{CG-Fold} drops $\res{p3e2e_r_cg_dn_acc}$ points ($p<10^{-3}$).

\subsection{Real MLP-Layer Single-Token Decode Speedup}
During autoregressive single-token decoding, reading the down-projection matrix $W_{\mathrm{down}}$ from GPU memory dominates MLP latency.
Because Eq.~\eqref{eq:fold} preserves the exact zero pattern $k_t$ of uncompensated pruning, we implement a fused two-stage Triton decode kernel that compacts active neuron indices on the GPU, loads only the corresponding rows of $W_{\mathrm{down}}^\top$, and fuses the bias addition $b_{\mathrm{fold}}$ into the output (full kernel design, per-model timings, and batched $T=512$ prefill benchmarks, where fused activation overhead is only $+1.10\%\text{--}1.79\%$ on SwiGLU, appear in Table~\ref{tab:triton_steady} and Figure~\ref{fig:triton_curve}, Appendix~\ref{app:triton}).

Across all five $\ge 7\text{B}$ models at $50\%$ sparsity, \textbf{CATS+MaskedFold} achieves \textbf{$1.23\times$--$1.45\times$ real end-to-end gated-MLP decode speedup over dense cuBLAS} and \textbf{$\res{p3tri_70b_cg50}\times$ at 70B scale} ($2.98\times$ at $80\%$ sparsity), matching FLAP latency within $+0.46\%$ (see Table~\ref{tab:triton_steady} for per-model timings).
Only on small 2B layers ($2048 \times 6144$), where $W_{\mathrm{down}}$ largely resides in L2 cache, does the gated-MLP block sit at break-even ($\res{p3tri_minicpm5_2b_cg50}\times$ full block, $\res{p3tri_minicpm5_2b_gemv50}\times$ matrix-vector multiply alone).

\FloatBarrier
\section{Architectural Boundary: Fine-Grained Mixture-of-Experts}
\label{sec:moe}

\begin{figure*}[t]
    \centering
    \includegraphics[width=0.92\linewidth]{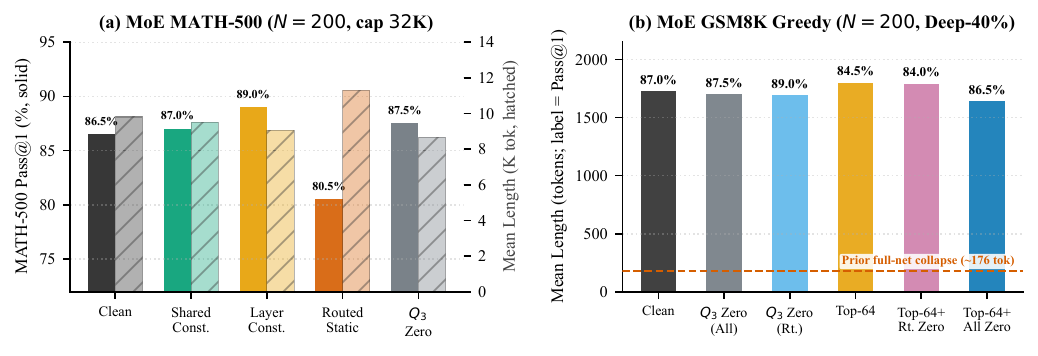}
    \caption{\textbf{Fine-grained MoE dissociation on Qwen3.6-35B-A3B (256 routed + 1 gated shared expert).} \emph{(a)} Low-truncation MATH-500 free generation ($N=200$, cap $32{,}768$, Clean trunc $6.0\%$): replacing only the shared expert's $Q_3$ with one constant matches Clean ($87.0\%$ vs.\ $86.5\%$, $9.5\text{K}$ vs.\ $9.8\text{K}$ tokens), whereas per-expert static replacement on routed experts drops pass@1 to $80.5\%$ ($p=0.0052$ vs.\ Shared) and inflates length to $11.3\text{K}$ ($p=0.0024$). \emph{(b)} Unfiltered GSM8K greedy free generation ($N=200$, deep-$40\%$ decode-only): sparsifying routed experts (\texttt{Top-64}) plus zeroing routed $Q_3$ causes no $\sim 176$-token collapse; modest shortening ($-9.4\%$, $p<10^{-3}$) appears only when shared-expert $Q_3$ is also removed.}
    \label{fig:moe}
\end{figure*}

\begin{table}[t]
\centering
\caption{\textbf{Low-truncation fine-grained MoE dissociation on Qwen3.6-35B-A3B (256 routed + 1 gated shared expert).} Teacher-forced MATH-500 KL ($N=64$), high-cap MATH-500 free generation ($N=200$, cap $32{,}768$, Clean trunc $6.0\%$, Mean / Median length), and 1{,}024-token clean-model NLL ($N=100$). Replacing only the shared expert with one constant matches Clean ($87.0\%$ vs.\ $86.5\%$, median $6{,}574$ vs.\ $6{,}471$; NLL $0.0970$ vs.\ $0.0967$), whereas per-expert routed static replacement significantly degrades pass@1 ($-6.0$ pp, $p=0.014$; $-6.5$ pp vs.\ Shared Const., $p=0.0052$), inflates length ($+1{,}510$ tok, $p=0.010$; $+1{,}793$ vs.\ Shared, $p=0.0024$), and nearly doubles truncation ($11.5\%$).}
\label{tab:moe}
\setlength{\tabcolsep}{2.0pt}
\scriptsize
\resizebox{\linewidth}{!}{%
\begin{tabular}{lrrrcc}
\toprule
MoE Intervention & TF KL & $R_{\mathrm{KL}}$ & Pass@1 & Mean / Med (Trunc\%) & NLL$_{1024}$ \\
\midrule
Clean & 0.0000 & --- & 86.5\% & 9800 / 6470 (6.0\%) & 0.0967 \\
\textbf{Shared Post-Gate Const.} & \textbf{0.00327} & \textbf{85.8\%} & \textbf{87.0\%} & \textbf{9517 / 6574} (5.0\%) & \textbf{0.0970} \\
Layer-Level Constant & 0.01584 & 31.3\% & 89.0\% & 9032 / 6018 (3.5\%) & 0.1157 \\
Routed Per-Expert Static (EB) & 0.01359 & 41.1\% & 80.5\% & 11309 / 6616 (11.5\%) & 0.1127 \\
$Q_3$ Zero (All Experts) & 0.02307 & 0.0\% & 87.5\% & 8636 / 4972 (4.5\%) & 0.1286 \\
$Q_3$ Zero (Routed Only) & 0.01316 & 43.0\% & --- & --- & --- \\
\midrule
\multicolumn{6}{l}{\emph{Unfiltered GSM8K greedy ($N=200$, cap $4{,}096$, deep-40\% decode-only, $3.5\%$ Clean trunc):}} \\
\multicolumn{6}{l}{Clean: 87.0\% (1728 tok) $|$ Top-64: 84.5\% (1799) $|$ Top-64+Rt.\ Zero: 84.0\% (1791, $p=0.903$)} \\
\multicolumn{6}{l}{All Zero: 87.5\% (1701) $|$ Rt.\ Zero: 89.0\% (1694) $|$ Top-64+All Zero: 86.5\% (1642, $-9.4\%$, $p<10^{-3}$)} \\
\bottomrule
\end{tabular}}
\end{table}

So far, every dense, hybrid-attention, and GeGLU model has followed the same closed-gate law.
Fine-grained Mixture-of-Experts models test where this picture reaches its architectural boundary: on Qwen3.6-35B-A3B (256 top-8 routed experts plus one always-active shared expert), static replacement works cleanly on the shared expert just like a dense MLP, yet fails on routed experts because dynamic router weights continually remix their biases.

\paragraph{Cold-expert sample noise is not the cause.}
A natural hypothesis for static failure on 256 experts is noisy estimation on rarely visited experts.
Measurement shows otherwise: on held-out MATH-500, only \textbf{$\res{moe_cold_mass_lt50}\%$} of total router weight mass falls on experts seen fewer than $50$ times during calibration ($\res{moe_cold_mass_n0}$ on unseen experts), and Empirical Bayes shrinkage ($\tau = 100$) brings negligible KL gain.

\paragraph{Shared versus routed dissociation.}
Table~\ref{tab:moe} and Figure~\ref{fig:moe}(a) reveal the true split on high-budget MATH-500 ($N=200$, cap $32{,}768$, baseline truncation $\res{moe_p3_clean_trunc}\%$).
Replacing \emph{only} the always-active shared expert's $Q_3$ with a single post-gate constant recovers \textbf{$\res{moe_tf_r_shpost}\%$} of teacher-forced KL and matches unmodified Clean across accuracy, length, truncation, and NLL ($87.0\%$ vs.\ $86.5\%$ pass@1, $p=0.907$; full metrics in Table~\ref{tab:moe}).
Adding per-expert static replacement on routed experts, however, drops pass@1 by $6.0$ points relative to Clean ($p=\res{moe_p3_eb_vs_cl_acc_p}$), inflates length by $1{,}510$ tokens ($p=\res{moe_p3_eb_vs_cl_len_p}$), and nearly doubles truncation to $\res{moe_p3_eb_trunc}\%$.
The mechanism is simple: multiplying static per-expert vectors by input-dependent router probabilities $w_{t,e}$ creates shifting mixtures $\sum_e w_{t,e}\mu_e$ that fail to cancel cleanly downstream, whereas a truly constant layer-level or shared-expert bias avoids router modulation.
(Unlike dense models, zeroing all MoE $Q_3$ shortens mean MATH-500 length by $1{,}164$ tokens, $p=\res{moe_p3_q3z_len_p}$, while keeping $87.5\%$ accuracy.)

\paragraph{Scope of sparse-plus-zero curtailment.}
On unfiltered GSM8K greedy decoding ($N=200$, $3.5\%$ baseline truncation; Figure~\ref{fig:moe}b), restricting deep-$40\%$ routed experts to top-64 neurons plus zeroing routed $Q_3$ does not trigger the $\sim 176$-token collapse reported on post-selected prompts under full-network sparsification~\citep{tigges2026goodfireneurons} ($1{,}791$ vs.\ $1{,}799$ tokens for top-64 alone, $p=0.903$).
A modest $-9.4\%$ shortening ($1{,}642$ tokens, $p<10^{-3}$, $86.5\%$ pass@1) appears only when shared-expert $Q_3$ is also removed.

\section{Related Work, Limitations, and Conclusion}
\label{sec:related}

\paragraph{Related Work.}
Our study connects three lines of research:
(1) \emph{gated MLP interpretability}~\citep{geva2021kv,gurnee2024universal,arora2026neuroncircuits,shone2026neuronbasis1,dam2026closedgates,tigges2026goodfireneurons}, where we isolate the 1-bit minimal-signal law across five families, show downstream MLP cascades dominate direct null-space scaling~\citep{stolfo2024confidence,sun2024massive,xiao2024streamingllm}, and identify why unconditional means and routed MoE constants fail;
(2) \emph{activation patching methodology}~\citep{wang2023ioi,zhang2024bestpractices,heimersheim2024activation,chan2022causalscrubbing,li2024optimalablation}, moving beyond zero-vs.-mean ablation by proving that the 1-bit mask $M$ supplies $+16.7\text{--}45.3$ percentage points of KL recovery beyond static constants; and
(3) \emph{activation sparsity and reasoning efficiency}~\citep{lee2024cats,liu2025teal,an2024flap,chen2025overthinking,wang2025nowait}, tracing CATS reasoning inflation to closed-gate pruning and introducing zero-extra-matmul conditional folding with real MLP-layer decode speedups.

\paragraph{Limitations.}
Three boundaries remain:
(1) our compact-index Triton kernel achieves $1.23\times$--$1.48\times$ gated-MLP decode speedup over dense cuBLAS on all $\ge 7\text{B}$ models at $50\%$ sparsity, yet sits near break-even ($0.97\times$) on small L2-resident 2B layers; translating per-layer MLP gains into full-model tokens-per-second speedup requires integrating the kernel into multi-batch serving engines alongside attention and the remaining dense layers;
(2) \textbf{CATS+MaskedFold} wins on $6/6$ Wikitext-2 KL, $5/5$ SwiGLU MATH-500 KL, and $6/6$ reasoning length preservation ($p=0.0026$), while pooled pass@1 over FLAP is $+1.50$ points ($p=0.071$) and non-reasoning Llama-3.1-8B is accuracy-neutral; and
(3) our MoE analysis examines one 256-expert checkpoint under deep-$40\%$ decode-only interventions, leaving full-network prefill-plus-decode MoE sparsification to future work.

\paragraph{Conclusion.}
Across seven 2B--35B models from five architectural families, closed-gate activations in SwiGLU and GeGLU MLPs obey a simple rule: each neuron carries one bit gating a fixed static bias.
That signal operates by holding downstream MLP layers at their learned operating points, separates dense-like shared MoE experts from dynamically routed ones, and accounts for virtually all compensable pruning error in $50\%$ CATS activation sparsity, enabling \textbf{CATS+MaskedFold} to match dense reasoning accuracy from Wikitext calibration alone while delivering $1.23\times$--$1.45\times$ real MLP-layer decode speedup over dense cuBLAS.

\clearpage
\bibliographystyle{plainnat}
\bibliography{references_v3}

\section*{Broader Impact Statement}
This work analyzes internal feed-forward mechanisms in open-weight language models and introduces a zero-extra-matmul bias-compensation method for training-free activation sparsity.
Explaining why activation pruning degrades reasoning traces and restoring fidelity without retraining can make sparse inference more accurate and energy-efficient.
Because all interventions run purely at inference time on open-weight models without training new capabilities or weakening safety mechanisms, we do not foresee direct misuse risks beyond those of general-purpose language models.

\appendix
\onecolumn
\section{Models, Experimental Protocols, and Extended Sparsity Controls}
\label{app:protocols}

\subsection{Model Suite and Layer Windows}
Table~\ref{tab:models_gates} summarizes our seven-model, five-family evaluation suite.
All models are evaluated in BF16 precision on NVIDIA GPUs using their official tokenizers and chat templates.
Primary interventions target the deepest $40\%$ of layers $\mathcal{L}_{\mathrm{deep}} = \{\lfloor 0.6 L\rfloor, \dots, L-1\}$.

\begin{table*}[t]
\centering
\caption{\textbf{Complete seven-model, five-family architectural evaluation matrix.} Models span dense softmax SwiGLU, hybrid linear-attention Gated-DeltaNet SwiGLU, sandwich-norm GeGLU with learned post-layer residual scalars, and a 256-expert fine-grained Mixture-of-Experts. All primary interventions target the deepest 40\% of layers $\mathcal{L}_{\mathrm{deep}} = \{\lfloor 0.6 L\rfloor, \dots, L-1\}$.}
\label{tab:models_gates}
\setlength{\tabcolsep}{4.2pt}
\scriptsize
\begin{tabular}{lllllll}
\toprule
Model & Family & Activation & Attention / Routing & Layers (Deep 40\%) & Width $(d, d_{\mathrm{ff}})$ & Evaluation Role \\
\midrule
MiniCPM5-2B & MiniCPM & SwiGLU (SiLU) & Dense Softmax & 42 (25--41) & $2048 \times 6144$ & Reasoning \& Sparsity \\
Qwen3.5-9B & Qwen & SwiGLU (SiLU) & Hybrid Gated-DeltaNet & 32 (19--31) & $4096 \times 12288$ & Hybrid Reasoning \& Sparsity \\
Qwen3-8B & Qwen & SwiGLU (SiLU) & Dense Softmax & 36 (21--35) & $4096 \times 12288$ & Reasoning \& Sparsity \\
Llama-3.1-8B-Instruct & Llama & SwiGLU (SiLU) & Dense Softmax & 32 (19--31) & $4096 \times 14336$ & General SwiGLU \& Sparsity \\
Mistral-7B-Instruct-v0.3 & Mistral & SwiGLU (SiLU) & Dense Softmax & 32 (19--31) & $4096 \times 14336$ & General SwiGLU \\
Gemma-4-31B-It & Gemma & GeGLU (GeLU$_{\tanh}$) & Sandwich-Norm + Residual Scalars & 60 (36--59) & $5376 \times 21504$ & Cross-Activation Reasoning \\
Qwen3.6-35B-A3B & Qwen & SwiGLU (SiLU) & 256-Expert MoE (top-8 + 1 shared) & 40 (24--39) & MoE (3B active) & Fine-Grained MoE Boundary \\
\bottomrule
\end{tabular}
\end{table*}

\subsection{Calibration Splits, Decoding Budgets, and Extended Sparsity Controls}
\begin{itemize}
    \item \textbf{Strictly disjoint calibration vs.\ evaluation splits}: Mechanistic MATH-500 experiments estimate $(\mu, p, \mu_+)$ on a disjoint $128$-prompt calibration split and evaluate on held-out prompts ($N=100$ for teacher-forced KL and 1{,}024-token NLL; $N=200$ for free generation). All activation-sparsity evaluations calibrate $(\tau_\ell, b^*, \mu^{\mathrm{pr}}, b_{\mathrm{fold}})$ \emph{exclusively} on Wikitext-2 validation ($128 \times 512$ tokens; or chat-formatted Wikitext-2 continuation turns for the Gemma-4 control), ensuring zero-shot transfer to MATH-500 and MMLU-Pro.
    \item \textbf{Low-truncation free-generation budgets}: All high-cap reasoning evaluations use continuous-batching vLLM decoding with symmetric budgets ($32{,}768$ tokens on MATH-500 and 35B MoE; $16{,}384$ on six non-math MMLU-Pro disciplines; $4{,}096$ on greedy GSM8K; $2{,}048$ on non-reasoning Llama-3.1-8B-Instruct). Table~\ref{tab:nonmath_sma} uses zero presence penalty throughout; Table~\ref{tab:sparsity_e2e} uses each model's official decoding parameters (presence penalty $1.5$ on Qwen3.5-9B, $0.0$ on all others). Strict pass@1 grades only final post-\texttt{</think>} answers and marks truncated outputs incorrect.
    \item \textbf{Comparison with post-multiplication magnitude pruning (TEAL) and $40\%$ CATS}: Thresholding post-multiplication $|a_t| \ge \tau_\ell$ (TEAL~\citep{liu2025teal}) at $50\%$ deep-$40\%$ sparsity restricts pruning to ultra-small outputs across all quadrants, leaving a much smaller uncompensated perplexity gap than CATS (e.g., MiniCPM5-2B: $18.58 \to 18.76$ under $50\%$ TEAL vs.\ $20.24$ under $50\%$ CATS; Llama-3.1-8B: $9.44 \to 9.30$ vs.\ $9.85$; Mistral-7B: $7.64 \to 7.66$ vs.\ $8.91$). At $40\%$ CATS sparsity, closed-gate dominance replicates across all six models ($\mathrm{share}_{\mathrm{closed}} = 82.3\%$ on MiniCPM5-2B, $88.5\%$ on Qwen3.5-9B, $108.5\%$ on Llama-3.1-8B, $119.1\%$ on Mistral-7B, and $101.5\%$ on Gemma-4-31B; on Qwen3-8B, uncompensated $40\%$ CATS perplexity nearly matches Dense).
\end{itemize}

\section{Mathematical Proofs and Architecture-Specific Residual Geometry}
\label{app:proofs}

\begin{proposition}[Exactness, Orthogonality, and 1-Bit Optimality of $S \times M \times A$]
\label{prop:sma}
Let $m_t \in \{0,1\}^{d_{\mathrm{ff}}}$ be a random binary indicator with $p = \mathbb{E}[m_t] \in (0,1]^{d_{\mathrm{ff}}}$, conditional active mean $\mu_+ = \mathbb{E}[a_t \mid m_t = 1]$, and unconditional mean $\mu = \mathbb{E}[a_t \odot m_t] = p \odot \mu_+$.
Defining $S = \mu$, $M_t = \mu_+ \odot (m_t - p)$, and $A_t = (a_t - \mu_+) \odot m_t$:
(1) $a_t \odot m_t = S + M_t + A_t$ holds deterministically at every token;
(2) $\mathbb{E}[M_t] = \mathbb{E}[A_t] = 0$ and $\mathbb{E}[M_t \odot A_t] = 0$, giving the additive variance split $\operatorname{Var}(a_t \odot m_t) = p(1-p)\mu_+^{\odot 2} + p\operatorname{Var}(a_t \mid m_t = 1)$; and
(3) among all functions of $m_t$ alone, $S + M_t = \mu_+ \odot m_t$ uniquely minimizes coordinatewise MSE.
\end{proposition}
\begin{proof}
Expanding $S + M_t + A_t = p\mu_+ + \mu_+ m_t - p\mu_+ + a_t m_t - \mu_+ m_t = a_t m_t$.
Since $m_t^2 = m_t$, $\mathbb{E}[M_t A_t] = \mathbb{E}[\mu_+ (1-p) (a_t - \mu_+) m_t] = \mu_+(1-p)\,p\,(\mathbb{E}[a_t \mid m_t=1]-\mu_+) = 0$.
Finally, $\mathbb{E}[a_t m_t \mid m_t] = \mu_+ m_t$ is the conditional expectation and hence the unique MSE-optimal estimator given $m_t$.
\end{proof}

\begin{proposition}[Zero-Extra-Matmul Conditional Folding and MSE Dominance Over FLAP]
\label{prop:fold}
For any binary keep mask $k_t \in \{0,1\}^{d_{\mathrm{ff}}}$ with pruning probability $q = 1 - \mathbb{E}[k_t]$ and conditional pruned mean $\mu^{\mathrm{pr}} = \mathbb{E}[a_t \mid k_t = 0]$, let $b_{\mathrm{fold}} = W_{\mathrm{down}}\mu^{\mathrm{pr}}$ and $b^* = W_{\mathrm{down}}(q \odot \mu^{\mathrm{pr}})$.
Then:
(1) $W_{\mathrm{down}}(a_t \odot k_t + \mu^{\mathrm{pr}} \odot (1-k_t)) = W_{\mathrm{down}}((a_t - \mu^{\mathrm{pr}})\odot k_t) + b_{\mathrm{fold}}$ identically while preserving exact zero pattern $k_t$; and
(2) \textbf{MaskedFold} reduces per-neuron input MSE relative to static FLAP by $\mathbb{E}[\|a_t - (a_t k_t + q\mu^{\mathrm{pr}})\|_2^2] - \mathbb{E}[\|a_t - (a_t k_t + \mu^{\mathrm{pr}}(1-k_t))\|_2^2] = \sum_{j=1}^{d_{\mathrm{ff}}} q_j (1 - q_j)\,(\mu_j^{\mathrm{pr}})^2 \ge 0$, strictly positive whenever $0 < q_j < 1$ and $\mu_j^{\mathrm{pr}} \neq 0$.
\end{proposition}
\begin{proof}
Part (1) follows from linearity of $W_{\mathrm{down}}$ and $1 - k_t = \mathbf{1} - k_t$.
For part (2), FLAP incurs squared error $(q_j \mu_j^{\mathrm{pr}})^2$ when kept ($k_{t,j}=1$, prob.\ $1-q_j$) and $\mathbb{E}[(a_{t,j} - q_j \mu_j^{\mathrm{pr}})^2 \mid k_{t,j}=0] = \operatorname{Var}(a_{t,j}\mid k_{t,j}=0) + ((1-q_j)\mu_j^{\mathrm{pr}})^2$ when pruned (prob.\ $q_j$).
Summing yields $\operatorname{MSE}_{\mathrm{FLAP},j} - \operatorname{MSE}_{\mathrm{MFold},j} = (1-q_j)q_j^2(\mu_j^{\mathrm{pr}})^2 + q_j(1-q_j)^2(\mu_j^{\mathrm{pr}})^2 = q_j(1-q_j)(\mu_j^{\mathrm{pr}})^2$.
\end{proof}

\paragraph{Residual-scalar chain rule and projection geometry on Gemma-4-31B-It.}
On Gemma-4-31B-It, each block applies a post-FFN RMSNorm followed by a learned post-layer residual scalar $s_\ell$ ($s_\ell \in [0.61, 0.90]$ for $\ell \in [36,58]$, $s_{59}=0.0364$).
Any direct residual write $\Delta h_\ell$ therefore reaches the final normalization layer attenuated by the exact chain-rule gain $c_\ell = \prod_{k=\ell}^{L-1} s_k$, which we incorporate into all direct-path injections and Fisher projections.
Furthermore, because pre-scalar layer-59 writes have high norm ($\|b\| = 19.49$, $76.5\%$ squared energy in 48 rogue coordinates) and strong final-norm weight anisotropy ($\gamma_{\mathrm{rms}} = 32.25$), projecting into dense $\gamma$-weighted unembedding subspaces mixes large opposing perturbations across coordinates prior to post-layer scaling (yielding $-206.8\%/-348.1\%$ KL recovery), whereas coordinate-aligned projections $P_{M_{\mathrm{rogue}}}$ ($+19.5\%$) and $P_{M_{\mathrm{rogue}}^\perp}$ ($+21.7\%$) stay cleanly bounded.

\section{Complete Eight-Arm $S \times M \times A$ Breakdown and Depth Controls}
\label{app:sma8}
\begin{table*}[t]
\centering
\caption{\textbf{Complete eight-arm $S \times M \times A$ KL breakdown and depth-window specificity controls across six models.} Left columns report mean full-vocabulary KL ($N=100$ MATH-500) for all seven non-trivial combinations of $(S, M, A)$ (the identity arm $(+S,+M,+A)$ verifies KL $\le 3.3\times 10^{-5}$ on every model). Right columns report $Q_3$-zero KL and pure-static recovery $R_{\mathrm{KL}}$ across Early-40\%, Mid-40\%, and Full-100\% layer windows: on all five SwiGLU models, zeroing $Q_3$ in early or middle layers induces $2\times\text{--}11\times$ larger KL disruption than in the deepest 40\%.}
\label{tab:sma8_depth}
\setlength{\tabcolsep}{2.7pt}
\scriptsize
\begin{tabular}{lrrrrrrrccc}
\toprule
Model & $(-,-,-)$ & $(-,-,+)$ & $(-,+,-)$ & $(-,+,+)$ & $(+,-,-)$ & $(+,-,+)$ & \textbf{$(+,+,-)$} & Early-40\% ($R$) & Mid-40\% ($R$) & Full-100\% ($R$) \\
\midrule
MiniCPM5-2B & 0.1153 & 0.0900 & 0.1082 & 0.0933 & 0.0325 & 0.0105 & \textbf{0.0133} & 1.337 (67\%) & 0.737 (70\%) & 2.344 (58\%) \\
Qwen3.5-9B & 0.0308 & 0.0221 & 0.0232 & 0.0185 & 0.0164 & 0.0061 & \textbf{0.0054} & 0.091 (30\%) & 0.097 (27\%) & 0.239 (37\%) \\
Qwen3-8B & 0.0584 & 0.0452 & 0.0471 & 0.0444 & 0.0405 & 0.0149 & \textbf{0.0140} & 0.327 (59\%) & 0.288 (20\%) & 0.568 (40\%) \\
Llama-3.1-8B & 0.0965 & 0.0596 & 0.0796 & 0.0562 & 0.0419 & 0.0115 & \textbf{0.0163} & 0.649 (59\%) & 0.746 (80\%) & 3.416 (77\%) \\
Mistral-7B & 0.1693 & 0.1192 & 0.1262 & 0.1004 & 0.0645 & 0.0193 & \textbf{0.0241} & 0.413 (40\%) & 0.710 (59\%) & 1.685 (63\%) \\
Gemma-4-31B & 0.0514 & 0.0443 & 0.0463 & 0.0509 & 0.0192 & 0.0059 & \textbf{0.0059} & 0.005 (-11\%) & 0.140 (36\%) & 0.214 (46\%) \\
\bottomrule
\end{tabular}
\end{table*}

\section{Full Causal Path Isolation, Logit Geometry, and Lexical Controls}
\label{app:mech}
Table~\ref{tab:m0_m1} reports full seven-model cascade isolation and logit-polar geometry.
In per-position entropy-matched temperature controls ($1{,}000$ clean-logit-rank-matched permutations), lexical enrichment of reflection tokens (e.g., ``Wait'', ``However'', ``Alternatively'') is model-dependent rather than uniform (significant positive enrichment at top-10\% entropy positions on Gemma-4-31B at $p_{\mathrm{Holm}}=0.003$, null on Qwen3-8B $p_{\mathrm{Holm}}=1.00$ and Qwen3.5-9B $p_{\mathrm{Holm}}=0.092$), matching our downstream-cascade operating-point account.
\begin{table*}[t]
\centering
\caption{\textbf{Full causal path isolation and scale-invariant logit-geometry diagnostics across all seven models.} Direct-path fraction $\phi_{\mathrm{direct}} = (\mathrm{KL}_{\mathrm{Zero}} - \mathrm{KL}_{\mathrm{Direct}})/(\mathrm{KL}_{\mathrm{Zero}} - \mathrm{KL}_{\mathrm{Layerwise}})$ is $\le 10.1\%$ on all 6/6 dense/hybrid/GeGLU models (and negative on 4/6). Freezing strictly past attention keys/values (or incoming recurrent states on Gated-DeltaNet) isolates same-position downstream MLP cascades ($\Delta_{\mathrm{MLP}} = \mathrm{KL}_{\mathrm{Direct}} - \mathrm{KL}_{\mathrm{Frozen\text{-}Past}}$) as dominating cross-position attention cascades ($\Delta_{\mathrm{Attn}} = \mathrm{KL}_{\mathrm{Frozen\text{-}Past}} - \mathrm{KL}_{\mathrm{Layerwise}}$) on 5/6 models (all except Gemma-4-31B). Logit-polar direction rotation dominates norm scaling on 6/7 models (all except Qwen3-8B, where scale accounts for $79.4\%$), and non-rogue coordinates ($P_{M_{\mathrm{rogue}}^\perp}$) carry far more KL recovery than rogue coordinates ($P_{M_{\mathrm{rogue}}}$) on 5/6 models.}
\label{tab:m0_m1}
\setlength{\tabcolsep}{3.4pt}
\scriptsize
\begin{tabular}{lrcrrrrr}
\toprule
Model & $\phi_{\mathrm{direct}}$ [95\% CI] & Cascade ($\Delta_{\mathrm{MLP}}$ / $\Delta_{\mathrm{Attn}}$) & Rot.\% & $|M_{\mathrm{rogue}}|$ & $P_{M_{\mathrm{rogue}}}$ KL & $P_{M_{\mathrm{rogue}}^\perp}$ KL & LV (Stat / Run) \\
\midrule
MiniCPM5-2B & 10.1\% [8.2, 12.1] & 0.0728 / 0.0052 & 84.6\% & 8 & 15.8\% & 71.9\% & 1.57 / 0.73 \\
Qwen3.5-9B & -78.4\% [-84.0, -73.0] & 0.0165 / 0.0093 & 99.9\% & 8 & 2.4\% & 47.2\% & 0.87 / 0.95 \\
Qwen3-8B & -153.2\% [-173.5, -134.6] & 0.0494 / 0.0086 & 20.6\% & 7 & -17.7\% & 2.9\% & 0.23 / 0.81 \\
Llama-3.1-8B & -17.8\% [-21.8, -14.0] & 0.0599 / 0.0067 & 88.8\% & 22 & -1.6\% & 59.3\% & 0.78 / 0.85 \\
Mistral-7B & -84.8\% [-92.6, -77.5] & 0.1815 / 0.0135 & 55.6\% & 4 & 3.3\% & 62.1\% & 4.85 / 1.38 \\
Gemma-4-31B & 5.9\% [4.9, 6.9] & 0.0026 / 0.0151 & 66.4\% & 46 & 19.5\% & 21.7\% & 0.02 / 0.03 \\
Qwen3.6-35B-A3B & --- & --- & 85.3\% & 2 & --- & --- & 0.59 / 1.06 \\
\bottomrule
\end{tabular}
\end{table*}

\section{58-Subset Direct-Path Fisher Evaluation and Quadrant Contrast}
\label{app:fisher}
\begin{table*}[t]
\centering
\caption{\textbf{Evaluation of the zero-parameter direct-path Fisher scaling prediction across 58 neuron subsets and four sign quadrants.} Across all six models, global calibration of the direct-path first-order Fisher law fails (only 2/6 pass global TOST equivalence and none achieve joint $R^2_{\mathrm{LB}}\ge 0.75$ and $\rho_{s,\mathrm{LB}}\ge 0.80$) because downstream MLP cascades violate the local linear approximation, even though within-layer gate-decile ordering achieves high $R^2$ ($0.43\text{--}0.98$, 3/6 passing Decile-10 TOST). Pure static recovery is sharply higher on closed-gate quadrants ($Q_3, Q_4$) than on open-gate quadrants ($Q_1, Q_2$) and magnitude-matched open-gate controls ($Q_3$-dist).}
\label{tab:fisher58}
\setlength{\tabcolsep}{3.8pt}
\scriptsize
\begin{tabular}{lrcrccrr}
\toprule
Model & Local Sets & Global $R^2$ ($\rho_s$) & Global TOST & Decile-10 $R^2$ (TOST) & $Q_3$ / $Q_4$ $R_{\mathrm{KL}}$\% & $Q_1$ / $Q_2$ $R_{\mathrm{KL}}$\% & $Q_3$-dist $R_{\mathrm{KL}}$\% \\
\midrule
MiniCPM5-2B & 56/58 & 0.819 (0.41) & FAIL & 0.872 (FAIL) & 72.2 / 77.4 & 13.3 / 6.3 & 24.2 \\
Qwen3.5-9B & 58/58 & 0.704 (0.93) & FAIL & 0.767 (FAIL) & 50.6 / 54.5 & 7.2 / -3.3 & 9.1 \\
Qwen3-8B & 51/58 & 0.015 (0.39) & FAIL & 0.951 (PASS) & 34.7 / 29.5 & -15.8 / -20.1 & 7.6 \\
Llama-3.1-8B & 58/58 & 0.376 (0.58) & FAIL & 0.425 (FAIL) & 55.4 / 35.2 & -3.3 / 9.0 & 10.8 \\
Mistral-7B & 58/58 & 0.796 (0.55) & PASS & 0.984 (PASS) & 61.9 / 63.5 & 3.7 / -0.1 & 9.5 \\
Gemma-4-31B & 58/58 & 0.277 (0.28) & PASS & 0.663 (PASS) & 37.0 / 33.7 & 38.5 / 33.2 & 10.0 \\
\bottomrule
\end{tabular}
\end{table*}

\section{Fused Prefill and Compact-Index $T=1$ Triton Decode Microbenchmarks}
\label{app:triton}
\begin{figure}[h]
    \centering
    \includegraphics[width=0.78\linewidth]{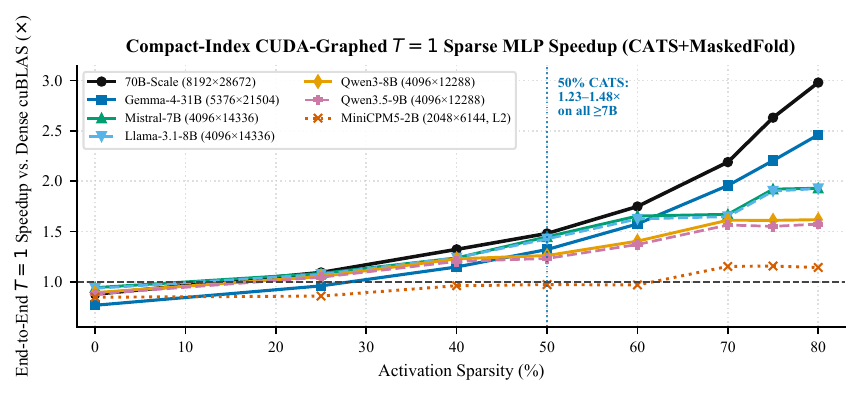}
    \caption{\textbf{End-to-end gated-MLP $T=1$ single-token decode speedup of our compact-index vectorized Triton pipeline (\textbf{CATS+MaskedFold}) over dense cuBLAS across $0\%$--$80\%$ sparsity (interleaved CUDA-graph replays, BF16).} All five $\ge 7\text{B}$ models and the 70B reference shape cross $1.0\times$ break-even at $10.3\%$--$28.3\%$ sparsity and achieve $1.23\times$--$1.48\times$ real MLP-layer speedup at $50\%$ sparsity ($1.57\times$--$2.98\times$ at $80\%$), while tiny L2-resident 2B layers sit near break-even ($0.97\times$ full block, $1.02\times$ GEMV-only at $50\%$).}
    \label{fig:triton_curve}
\end{figure}

To realize real wall-clock speedups during memory-bandwidth-bound single-token decoding ($T=1$) without CPU synchronization or scalar-predicate branching stalls, we implement a two-stage Triton pipeline:
(1) a fused activation-and-compaction kernel computes $\sigma(g)\cdot u$, applies the magnitude mask, subtracts $\mu^{\mathrm{pr}}$ on kept entries, and compacts active \texttt{(index, value)} pairs on the GPU using one atomic add per 512-element block;
(2) a vectorized 2D-tile split-$K$ indirect-gather GEMV streams only the active rows of $W_{\mathrm{down}}^\top$ in coalesced loads and fuses $b_{\mathrm{fold}}$ addition into the reduction epilogue.
All $T=1$ timings in Table~\ref{tab:triton_steady} and Figure~\ref{fig:triton_curve} are measured via interleaved CUDA-graph replays against CUDA-graphed dense cuBLAS in BF16 (matching production LLM decode); batched prefill ($T=512$) compares eager PyTorch launch overhead ($+35.9\%\text{--}61.3\%$) against our single-pass fused Triton activation kernel ($+1.10\%\text{--}1.79\%$ pure activation overhead on all five SwiGLU models).

\begin{table*}[t]
\centering
\caption{\textbf{Fused prefill ($T=512$) and compact-index CUDA-graphed single-token ($T=1$) sparse GEMV microbenchmark (BF16).} Left columns compare eager PyTorch launch overhead against our single-pass fused Triton activation kernel at $T=512$ ($+1.10\%\text{--}1.79\%$ pure activation overhead on 5/5 SwiGLU models). Right columns benchmark our zero-CPU-sync block-compacted vectorized Triton $T=1$ decode pipeline (fused GLU+mask+fold+compaction followed by 2D-tile split-$K$ indirect-gather GEMV, measured via interleaved CUDA-graph replays matching production decode) against CUDA-graphed dense cuBLAS. At 50\% sparsity, \textbf{CATS+MaskedFold} achieves \textbf{$1.23\times$--$1.45\times$} real wall-clock end-to-end speedup over dense cuBLAS on all 5/5 $\ge 7\text{B}$ models ($1.48\times$ at 70B scale; break-even sparsity $10.3\%$--$28.3\%$) while matching FLAP latency within $+0.46\%$ (and staying near break-even at $0.97\times$ E2E / $1.02\times$ GEMV-only on L2-resident 2B layers). Max Err is the BF16 max absolute error vs.\ an FP32 reference.}
\label{tab:triton_steady}
\setlength{\tabcolsep}{2.6pt}
\scriptsize
\resizebox{\textwidth}{!}{%
\begin{tabular}{lcccccccc}
\toprule
Model & $(d, d_{\mathrm{ff}})$ & $T=512$ Eager / Fused Act $\Delta$ & $T=1$ Dense / \textbf{MF} ($\mu$s) & \textbf{50\% Speedup} (GEMV) & MF vs.\ FLAP & 70\% / 80\% Spd. & Break-Even $s^*$ & Max Err \\
\midrule
MiniCPM5-2B & 2048$\times$6144 & +35.9\% / +1.79\% & 12.3 / \textbf{12.7} & \textbf{0.97$\times$} (1.02$\times$) & +0.46\% & 1.15$\times$ / 1.14$\times$ & 61.7\% & 0.0156 \\
Qwen3.5-9B & 4096$\times$12288 & +56.8\% / +1.64\% & 25.0 / \textbf{20.3} & \textbf{1.23$\times$} (1.27$\times$) & -0.50\% & 1.56$\times$ / 1.57$\times$ & 18.2\% & 0.0078 \\
Qwen3-8B & 4096$\times$12288 & +57.9\% / +1.10\% & 25.3 / \textbf{20.0} & \textbf{1.26$\times$} (1.27$\times$) & -1.48\% & 1.61$\times$ / 1.62$\times$ & 16.9\% & 0.0078 \\
Llama-3.1-8B & 4096$\times$14336 & +59.0\% / +1.14\% & 30.0 / \textbf{21.0} & \textbf{1.43$\times$} (1.57$\times$) & -0.93\% & 1.65$\times$ / 1.93$\times$ & 11.8\% & 0.0078 \\
Mistral-7B & 4096$\times$14336 & +60.6\% / +1.13\% & 29.9 / \textbf{20.6} & \textbf{1.45$\times$} (1.54$\times$) & -1.43\% & 1.67$\times$ / 1.93$\times$ & 10.3\% & 0.0078 \\
Gemma-4-31B & 5376$\times$21504 & +61.3\% / +6.71\% & 49.4 / \textbf{37.4} & \textbf{1.32$\times$} (1.33$\times$) & -0.41\% & 1.96$\times$ / 2.46$\times$ & 28.2\% & 0.0078 \\
70B-Scale Ref. & 8192$\times$28672 & --- / --- & 82.2 / \textbf{55.5} & \textbf{1.48$\times$} (1.48$\times$) & -0.03\% & 2.19$\times$ / 2.98$\times$ & 14.3\% & 0.0156 \\
\bottomrule
\end{tabular}}
\end{table*}

\end{document}